%% file: main.tex
\documentclass[journal,10pt]{IEEEtran}

\usepackage[T1]{fontenc}
\usepackage{amsmath,amssymb,amsthm}
\usepackage{newtxtext}
\usepackage[cmintegrals]{newtxmath}
\usepackage{bm}
\usepackage{graphicx}
\usepackage[table,dvipsnames]{xcolor}
\usepackage{booktabs,multirow,makecell,colortbl,array}
\usepackage[group-separator={,},group-minimum-digits=4,detect-weight=true]{siunitx}
\usepackage{tikz}
\usetikzlibrary{arrows.meta,positioning,calc,shapes.geometric,shapes.misc,
  decorations.pathreplacing,patterns,backgrounds,fit,shadows.blur,3d}
\usepackage{microtype}
\usepackage{cite}
\usepackage{balance}
\usepackage[hidelinks]{hyperref}
\usepackage{orcidlink}
\usepackage[capitalise,nameinlink]{cleveref}
\crefname{equation}{Eq.}{Eqs.}
\crefname{appendix}{Appendix}{Appendices}

\input{macros}

\input{figures/icons}



\begin{document}

\title{Part-Evidence Memory: Causal and Attributable\\
Temporal Accumulation for mmWave Radar\\ Human Mesh Recovery}

\author{%
  Haochen~Chai\,\orcidlink{0009-0007-4785-2912} and
  Haobo~Li\,\orcidlink{0000-0002-8464-9565}%
  \thanks{H.~Chai and H.~Li are with Biomedical Engineering, School of Science and Engineering,
  University of Dundee, Dundee DD1~4HN, U.K. (e-mail: 2619877@dundee.ac.uk; hli005@dundee.ac.uk).}%
}

\markboth{CHAI AND LI: PART-EVIDENCE MEMORY FOR MMWAVE RADAR HUMAN MESH RECOVERY}%
{CHAI AND LI: PART-EVIDENCE MEMORY FOR MMWAVE RADAR HUMAN MESH RECOVERY}

\maketitle

\input{sections/00_abstract}
\input{sections/01_intro}
\input{sections/02_related}
\input{sections/03_method}
\input{sections/04_protocol}
\input{sections/05_results}
\input{sections/06_discussion}

\appendices
\crefalias{section}{appendix}
\input{sections/A_derivations}
\input{sections/B_returns}

\bibliographystyle{IEEEtran}
\bibliography{refs}

\end{document}

%% file: macros.tex
\definecolor{pOrange}{HTML}{F86500}
\definecolor{pCyan}{HTML}{C8E8F0}
\definecolor{pCream}{HTML}{F8F0E7}
\definecolor{pRose}{HTML}{D08888}
\definecolor{pLav}{HTML}{9B80B0}
\definecolor{pTaupe}{HTML}{A8988F}
\definecolor{pSalmon}{HTML}{F08888}
\definecolor{pBlue}{HTML}{A8D0F7}
\definecolor{pPink}{HTML}{EDBAB8}
\definecolor{pTeal}{HTML}{88B0BC}
\definecolor{pSage}{HTML}{B0CC93}
\definecolor{pLav2}{HTML}{B09AC0}
\definecolor{pInk}{HTML}{2E3440}
\definecolor{pGrey}{HTML}{E6E6E6}
\definecolor{pDark}{HTML}{5B6770}
\colorlet{cPath}{pOrange}
\colorlet{cGRU}{pLav}
\colorlet{cPDM}{pTeal!85!black}
\colorlet{cMF}{pTaupe!90!black}
\colorlet{cA5}{pRose}

\newcommand{\memname}{part-evidence memory}
\newcommand{\Memname}{Part-evidence memory}
\newcommand{\Ours}{PEM}               %
\newcommand{\basename}{part-decay memory}

\newcommand{\Base}{PDM}               %
\newcommand{\MF}{MF}                 %
\newcommand{\R}{\mathbb{R}}

\newcommand{\clip}{\operatorname{clip}}
\newcommand{\sig}{\sigma}
\newcommand{\LN}{\operatorname{LN}}
\newcommand{\mumax}{\mu_{\max}}
\newcommand{\Jp}{J}                   %

\newtheorem{proposition}{Proposition}
\newtheorem{lemma}{Lemma}

\theoremstyle{definition}

\theoremstyle{remark}

\tikzset{
  >={Stealth[length=4pt,width=3.2pt]},
  flow/.style={-{Stealth[length=4.2pt,width=3.4pt]},line width=0.75pt,draw=pInk!80},
  dflow/.style={flow,dashed,dash pattern=on 2.2pt off 1.6pt},
  thinflow/.style={-{Stealth[length=3.2pt,width=2.6pt]},line width=0.5pt,draw=pInk!70},
  module/.style={rounded corners=3pt,draw=pDark!70,line width=0.55pt,fill=pGrey!70,
    align=center,font=\sffamily\scriptsize,inner sep=2.5pt},
  panel/.style={rounded corners=6pt,draw=#1!70!black,line width=0.5pt,fill=#1!35},
  paneltitle/.style={font=\sffamily\bfseries\scriptsize,text=#1},
  op/.style={circle,draw=pInk,line width=0.6pt,fill=white,inner sep=0pt,minimum size=9pt},
  lbl/.style={font=\sffamily\scriptsize,text=pInk,align=center,inner sep=1pt},
  mathlbl/.style={font=\scriptsize,text=pInk,inner sep=1pt},
}

%% file: figures/icons.tex
\pgfdeclarelayer{panels}
\pgfdeclarelayer{edges}
\pgfsetlayers{panels,edges,main}

\colorlet{partT}{pTaupe!95!black}
\colorlet{partA}{pOrange}
\colorlet{partB}{pLav}
\colorlet{partC}{pTeal!90!black}
\colorlet{partD}{pSage!85!black}

\tikzset{
  bridge/.style={preaction={draw=white,line width=2.4pt,-}},
  mixnode/.style={circle,draw=pInk,line width=0.6pt,fill=white,inner sep=0pt,minimum size=11pt,font=\scriptsize},
  tag/.style={rounded corners=2pt,draw=#1!70!black,fill=#1!35,line width=0.45pt,inner sep=1.8pt,font=\sffamily\scriptsize},
  smallmod/.style={rounded corners=2.5pt,draw=pDark!70,fill=white,line width=0.5pt,inner sep=2.2pt,font=\sffamily\scriptsize,align=center},
  greymod/.style={rounded corners=2.5pt,draw=pDark!70,fill=pGrey!80,line width=0.5pt,inner sep=2.2pt,font=\sffamily\scriptsize,align=center},
  e/.style={-{Stealth[length=3.6pt,width=3pt]},line width=0.6pt,draw=pInk!85,rounded corners=1.5pt},
  ethin/.style={-{Stealth[length=3pt,width=2.6pt]},line width=0.45pt,draw=pInk!75,rounded corners=1.5pt},
  estate/.style={-{Stealth[length=4pt,width=3.4pt]},line width=1.0pt,draw=pLav!85!black,rounded corners=1.5pt},
  edash/.style={e,dash pattern=on 2pt off 1.4pt},
  noarrow/.style={-},
}

%% file: sections/00_abstract.tex
\begin{abstract}
Monitoring how people move at home and in care needs a sensor that works in darkness without recording
appearance. Millimeter-wave radar meets these needs, but each window sees only part of the body: limbs
seen edge-on or behind the torso return few echoes. Learned recurrent models weight the past implicitly,
and classical filters need a physical motion model. Our \emph{part-evidence memory} for radar human mesh
recovery instead runs a fading-memory filter on each learned body-part token, weighting every window by
the part's share of radar returns. A part without returns keeps its state, and each state is a
closed-form weighted average of past observations, so its supporting windows can be read off. The memory
adds 0.43\% parameters, a constant 0.6\,ms per frame and a 4.6\,kB state per person. Under a locked
protocol with one opening of each M4Human test set, it lowers the cross-action vertex error by
3.0\,mm over the same network trained without memory and by 1.7\,mm over a gated recurrent unit, most
at the wrists and feet, and on mmBody, from another radar, by 1.1\,mm in every scene. In validation
tests, memory-free blocks ten times its size do not reproduce the cross-action gain, and when a limb
loses its returns the evidence weights cut the error rise of that limb by 0.9\,mm, an advantage that
largely vanishes with shuffled evidence. The model reaches the lowest vertex errors among published
radar-only methods on both benchmarks. Code is available at \url{https://github.com/rtb-1005/Part-Evidence-Memory}.
\end{abstract}


%% file: sections/01_intro.tex
\section{Introduction}
\label{sec:intro}

\IEEEPARstart{M}{any} applications of mobile and ubiquitous computing need to follow how a person's body
moves over long periods: monitoring older adults who live alone, following rehabilitation exercises at
home, and assessing gait and daily activity~\cite{li2018multisensory,fioranelli2019healthcare,li2021gait}.
Cameras raise privacy concerns in homes and care rooms, and they fail in darkness and smoke.
Millimeter-wave (mmWave) radar avoids both problems: it works in darkness and smoke, through clothing and
light occluders, and it does not record identifiable appearance~\cite{rfpose,mmmesh,mmbody,hupr}. Radar
has long been used to recognise activities and gait patterns in continuous data
streams~\cite{shrestha2020continuous,li2021gait}. Recovering a full parametric body mesh from radar,
rather than an activity label or a handful of keypoints, would give such applications the posture of
every limb, and it has become an active benchmark problem~\cite{m4human,radardino}.

\begin{figure}[t]
  \centering
  \resizebox{\columnwidth}{!}{\input{figures/fig_teaser}}
  \caption{Why accumulate evidence per body part. Top: radar returns in four consecutive windows,
  coloured by body part; returns from the left forearm and wrist (orange, circled) are present in the
  first two windows and missing in the last two. Middle: the evidence weight $\omega_s$ that our memory
  computes for this part from its share of returns. Bottom: the resulting closed-form weight
  $\alpha_{t,s}$ of each past window in the memory state $h_t$ (\cref{eq:alpha}; purple), and the
  weights of a constant gain ($\omega\equiv1$, grey). Both sets are non-negative and sum to one; with
  the evidence gain $89\%$ of the state comes from the two windows that observed the wrist, with the
  constant gain $45\%$. Values are illustrative ($\lambda=0.9$ in both cases), computed exactly from
  \cref{eq:gamma,eq:update,eq:mass}.}
  \label{fig:teaser}
\end{figure}
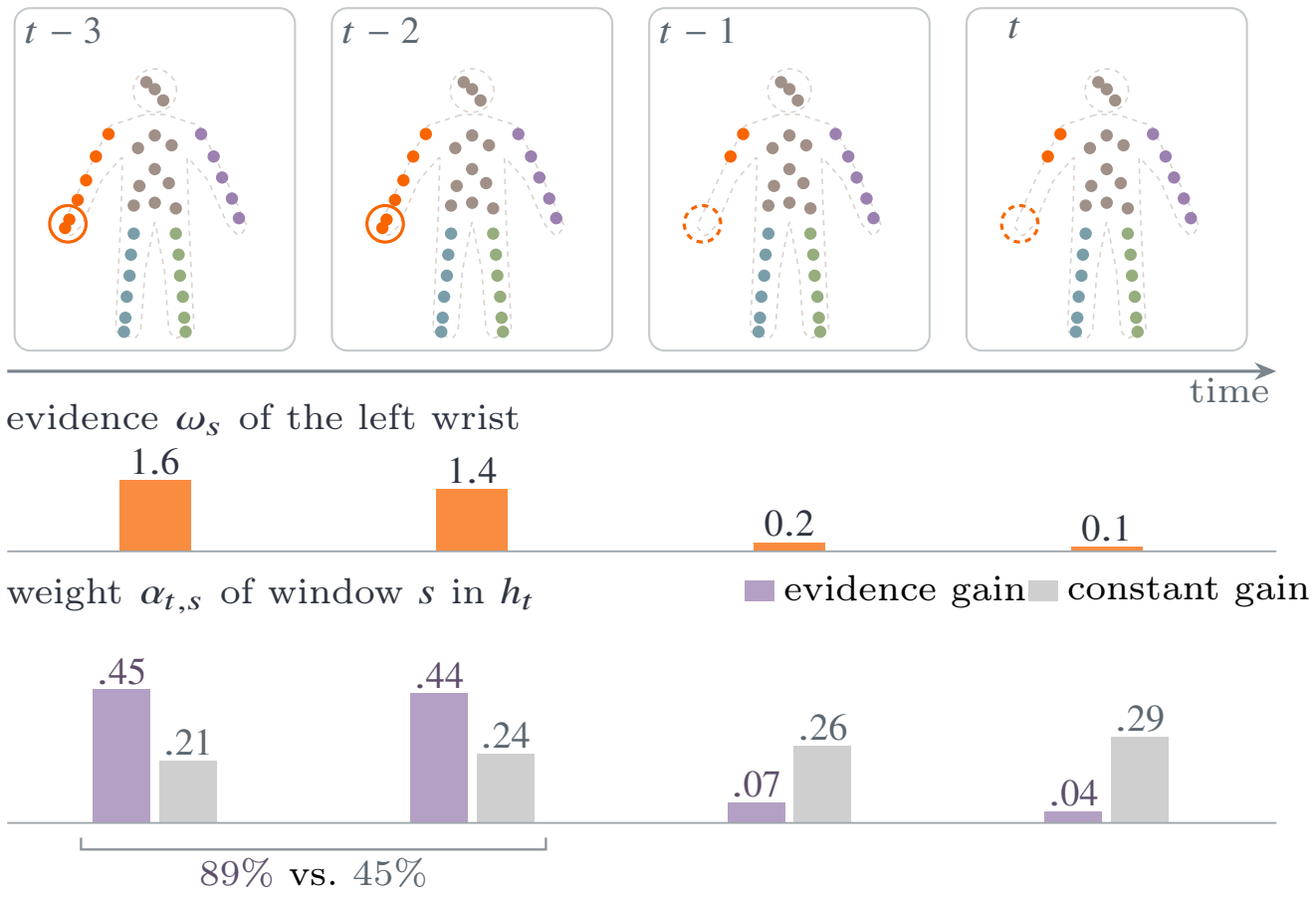

Radar observes the body very unevenly. Returns concentrate on surfaces that face the array; a forearm
that turns edge-on, an ankle that leaves the main lobe, or a hand that passes behind the torso produces
few or no echoes in a given window, while the torso is seen in almost every window. Within $10$\,cm of the
ground-truth joints of the M4Human S3 validation set, the elbows, wrists, knees and ankles receive no
return in $4$--$15\%$ of frames, against $0.5\%$ at the upper spine, and on the training sequences of
mmBody the ankles receive none in more than $80\%$ of frames (\cref{app:returns}). On M4Human the gaps also persist:
once a limb neighbourhood is empty, the next frame is empty again in $21$--$60\%$ of cases, against $6\%$ at
the upper spine. A per-window
estimator must therefore infer the poorly observed parts from the parts it does see, and its estimate
for a limb is supported by little evidence exactly when that limb is hardest to place. The same limb is
often well observed a few windows earlier. This suggests two design principles for a temporal model: context should be accumulated
\emph{per body part}, and each window should count \emph{in proportion to the evidence it provides for
that part} (\cref{fig:teaser}). We call them per-part accumulation and evidence weighting.

In these applications a radar mesh estimator runs continuously, and its temporal model has to meet three
requirements. It must run as a causal stream whose memory and computation per step do not grow with the
length of the recording, since a monitor runs for hours and keeps a state for every person in view. It
must keep the estimate of a limb usable while the limb returns few or no echoes, since a limb that turns
edge-on or passes behind the torso can lose its returns for several windows. And it should show which
earlier observations an estimate rests on: a change in gait or in the range of motion of a limb means
something different when it was observed than when it was carried over from earlier windows. Generic
recurrent or attention-based modules can run causally, and streaming radar models with a long causal
state have recently helped on M4Human~\cite{rastream}, but they learn what to carry over from a
per-window representation and weight the past implicitly: which earlier windows a prediction relied on
can only be estimated after the fact. Classical state estimation offers the opposite trade-off: a
Kalman-type filter weights each observation explicitly, but it requires a state-space model of a
physical quantity, which a learned body representation does not
provide~\cite{kalman1960,revach2022kalmannet,becker2019rkn}.

We place a filter of the second kind \emph{inside} a learned mesh estimator, at the level of body-part
tokens. A per-window front end summarises each radar window by $22$ part tokens and, for each part, an
evidence summary: where the part's returns lie relative to the body and what share of the window's
returns the part receives. The \memname{} keeps a latent estimate and an evidence mass for every part.
Each new window adds an evidence weight derived from the part's share of returns, the previous mass
fades by a learned retention factor, and the new estimate is the mass-weighted average of the old
estimate and the new observation. This update is the information form of a fading-memory filter, so the
state is a convex combination of the part's past observations with weights known in closed form. The
design meets the three requirements by construction: each step costs $O(1)$ and the state takes
$4.6$\,kB per person, a window in which a part receives no returns leaves the state of that part
unchanged instead of overwriting it, and the closed-form weights show which earlier windows the state of
each part draws on. With constant weights the same update becomes the \basename{} (\Base{}), which
accumulates per part but ignores the evidence; comparing the two separates the two design principles.

Our contributions are as follows.
\begin{itemize}
  \item We introduce a part-evidence memory for radar human mesh recovery: a causal per-part accumulator
  on part tokens whose observation weights come from the radar returns assigned to each part, with
  $19{,}011$ parameters, an $O(1)$ stream and a $4.6$\,kB state per person, so that its cost does not grow
with the length of a recording.
  \item We show that its update is the information form of a fading-memory filter and derive an exact
  temporal attribution of the state, bounds on its memory length and its steady state, and a geometric
  reading of the evidence summary and the position anchor (\cref{app:derivations}).
  \item We test the two principles separately under a protocol locked before the official test sets
  were opened for this study (three M4Human benchmarks, three seeds, identical Stage-1 weights, step
  counts, sample order and selection rule, one sealed opening per test set, recording-level paired
  bootstrap intervals): four arms differ only in the temporal module (none, \Base{}, a GRU and ours).
  Two analyses on the validation set add residual blocks without memory of up to ten times our
  size, and mask the returns of single limbs while altering the evidence entering the memory.
  \item We repeat the controlled comparison on mmBody~\cite{mmbody}, recorded with a different radar that
  delivers point clouds, in seven scenes including smoke, rain and an occluded radar, and compare with
  published radar-only methods on both benchmarks, on mmBody under both ground-truth crops in use.
\end{itemize}

Per-part accumulation is the main source of the gain. It lowers the cross-action World vertex error by $3.0$\,mm
relative to a memory-free model with the same training and by $1.7$\,mm relative to a GRU, mostly at the
wrists and feet, and the mmBody vertex error by $1.1$\,mm, in every scene for every seed. A residual
block without memory, as large as ours or ten times larger, lowers the validation error of the
memory-free model by only $0.03$\,mm, so the gain comes from earlier windows and not from the added parameters. Evidence weighting
matches the constant gain in whole-body averages on clean M4Human data and adds its advantage where
returns are lost: in unmodified windows in which a wrist or ankle has returns in only some of the input
frames it lowers the error of that part by a further $0.95$\,mm, it lowers the mmBody error by $0.46$\,mm, mostly where the radar is covered, and it reduces the
rise in error when the returns of a limb are masked for a few frames, an advantage that largely
vanishes when the evidence is shuffled. The attribution weights give an exact account of the part
state (\cref{sec:discussion}).

The code is publicly available at \url{https://github.com/rtb-1005/Part-Evidence-Memory}.

%% file: figures/fig_teaser.tex
\includegraphics{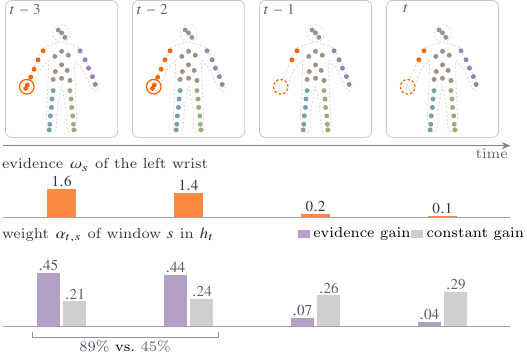}

%% file: sections/02_related.tex
\section{Related Work}
\label{sec:related}

Radio-frequency human sensing has moved from skeletons to full body meshes. Early RF systems estimated 2-D and 3-D skeletons from radio heatmaps, often with a camera teacher during
training~\cite{rfpose,rfpose3d}. With commodity mmWave arrays, point-cloud and tensor representations
were used for skeletal pose~\cite{hupr,rtpose} and for dynamic parametric meshes~\cite{mmmesh}, and
datasets such as mmBody~\cite{mmbody} and M4Human~\cite{m4human} made mesh recovery from radar a
benchmarked task. On M4Human, RT-Mesh regresses SMPL-X parameters from radar tensors~\cite{m4human},
RadarDINO distils a visual foundation model into a radar encoder during training~\cite{radardino}, and
streaming models carry a causal state across windows~\cite{rastream}. On mmBody, mmDiff refines
radar poses with a diffusion model~\cite{mmdiff}, and AdaptiveFusion fuses radar, camera and depth
inputs and also reports radar-only results~\cite{adaptivefusion}. Our front end is radar-only at
training and test time and uses no camera teacher; our contribution is orthogonal to the choice of
front end and concerns how temporal evidence is accumulated.

Temporal models for point sets and human bodies usually learn what to carry forward, which leaves their use of the past implicit. Point-cloud sequence networks aggregate features across frames with spatio-temporal
convolutions or attention~\cite{p4transformer}, and video-based human mesh recovery
commonly places a recurrent or attention module on per-frame features~\cite{vibe}. Their dependence on
past inputs can only be estimated after the fact, e.g.\ by gradients or input perturbations~\cite{sundararajan2017ig}. We insert a structured
recurrence at the level of body-part tokens, and we compare it against a gated recurrent unit
(GRU)~\cite{cho2014gru} placed at exactly the same point.

Our update belongs to the Kalman family of fading-memory estimators~\cite{kalman1960,jazwinski1970}.
KalmanNet learns the gain of a partially known state-space model~\cite{revach2022kalmannet}, and recurrent
Kalman networks learn a factorised latent state with closed-form updates~\cite{becker2019rkn}. Both
filter a modelled quantity. We instead filter learned part embeddings inside a mesh estimator, compute
the observation weight from the radar evidence assigned to each part, and use the closed-form weights to
describe the state, not to produce calibrated uncertainty.

%% file: sections/03_method.tex
\section{Method}
\label{sec:method}

\begin{figure*}[t]
  \centering
  \resizebox{\textwidth}{!}{\input{figures/fig_arch}}
  \caption{Overview. \textbf{(a)}~A per-window front end encodes the four most recent radar frames,
  queries features only at voxels with non-zero returns in the last frame, and pools them into $22$
  part tokens $z_{t,j}$ together with a part-evidence summary $e_{t,j}=(c_{t,j},r_{t,j})$: the centre of
  the part's returns relative to the body centre $\bar p_t$ and the part's share of the returns.
  \textbf{(b)}~The \memname{} runs independently for every part (lower left: one part, one step). A small gate turns the evidence into an
  observation weight $\omega_t$ and a retention factor $\lambda_t$; the retained mass $\tilde\mu_t$ and
  $\omega_t$ give the mixing coefficient $\gamma_t$, which updates the latent state $h$ and the position
  anchor $\pi$ by convex interpolation. The memory writes back through a zero-initialised projection
  $W_p$. \textbf{(c)}~Skeleton-biased attention and a fixed SMPL-X layer read out the mesh.
  \textbf{(d)}~At test time the memory runs as a causal stream with a reset at every recording start
  and frame gap; the state $h_t$ is a convex combination of past observations with closed-form weights
  $\alpha_{t,s}$ (illustrative values).}
  \label{fig:arch}
\end{figure*}
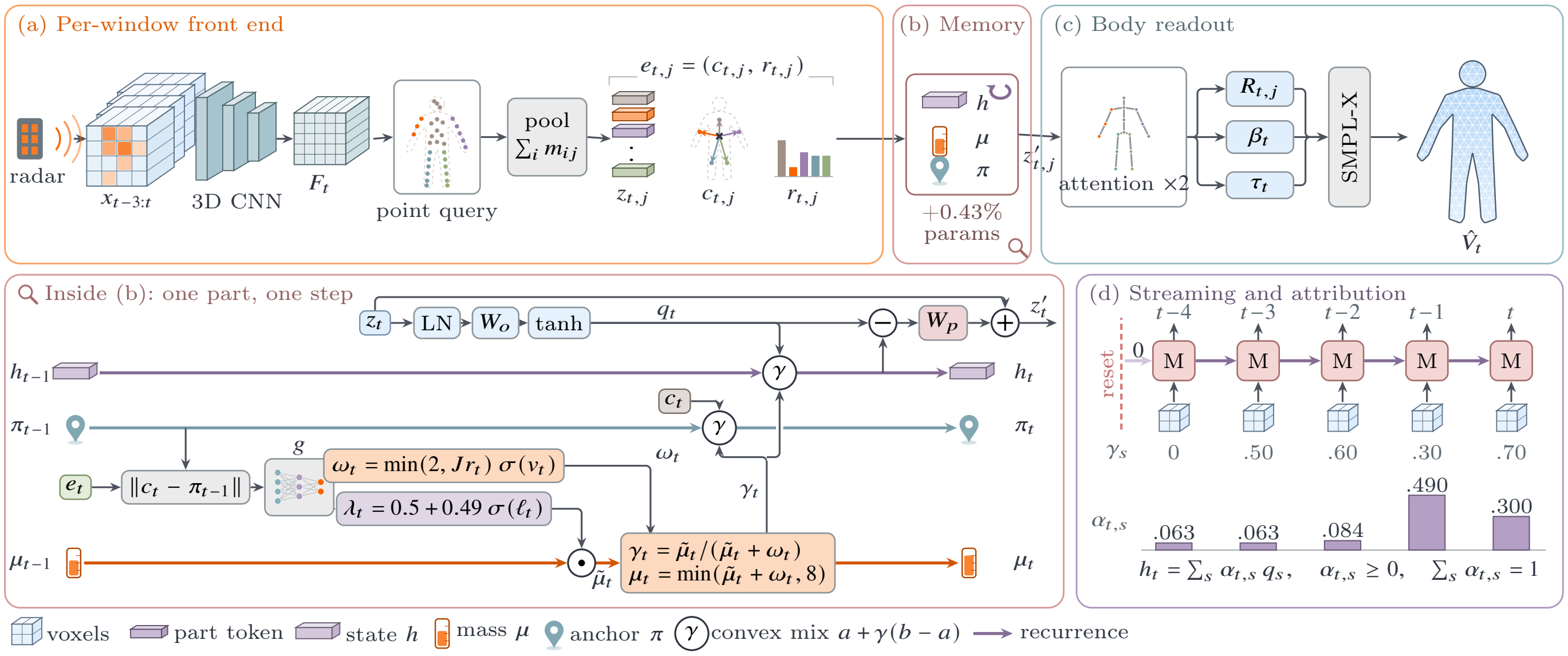

We describe the per-window front end only as far as the memory interface requires (\cref{sec:frontend}),
then the \memname{} (\cref{sec:memory}), its analytical properties (\cref{sec:filter}), and training and
streaming inference (\cref{sec:training}); \cref{fig:arch} summarises the model and \cref{tab:notation}
lists the notation.

\subsection{Per-window front end}
\label{sec:frontend}

Each input window consists of the four most recent signed range--azimuth--elevation radar volumes.
A radar-only crop of $48\times48\times24$ voxels ($5\times5\times10$\,cm) is encoded by an early-fusion
3D network, and features are then sampled only at voxels carrying non-zero returns in the most recent
frame (\emph{occupancy-point queries}). Each query point $i$, at position $x_i$ in metres and with
feature $f_i$, receives an occupancy logit $o_i$ and a soft assignment $a_{ij}$, $\sum_j a_{ij}=1$, to
the $\Jp=22$ SMPL-X body parts~\cite{smplx}. With $w_i=\sig(o_i)$ and $m_{ij}=w_i a_{ij}$, the window is
summarised by $\Jp$ part tokens
\begin{equation}
  z_j=\phi\!\Big(\Big[\tfrac{\sum_i m_{ij} f_i}{\sum_i m_{ij}},\; c_j,\; r_j,\; e^{\mathrm{id}}_j\Big]\Big)\in\R^{192},
  \label{eq:tokens}
\end{equation}
\begin{equation}
  c_j=\frac{\sum_i m_{ij}\,(x_i-\bar p)}{\sum_i m_{ij}},\qquad
  r_j=\frac{\sum_i m_{ij}}{\sum_i w_i},
  \label{eq:evidence}
\end{equation}
where $\bar p=\sum_i w_ix_i/\sum_i w_i$ is the occupancy-weighted centroid of the query points,
$e^{\mathrm{id}}_j$ is a learned part embedding and $\phi$ a linear map. The pair $e_j=(c_j,r_j)$
is the \emph{part evidence}: $c_j$ is where the part's returns lie relative to the body centre and
$r_j\in[0,1]$, $\sum_j r_j=1$, is the share of the window's returns that the part receives
(\cref{app:geometry} gives the geometric interpretation). The tokens pass through two layers of
skeleton-biased attention and are read out as per-part 6D rotations~\cite{zhou2019rot6d}, shape
coefficients $\beta$ and a translation $\tau=\bar p+0.5\tanh(\cdot)$ that drive a fixed SMPL-X layer.
The front end has $4{,}446{,}907$ parameters and, without memory, processes every window independently.

\begin{table}[t]
  \centering
  \caption{Notation for one body part $j$ (index dropped) at step $t$.}
  \label{tab:notation}
  \footnotesize
  \setlength{\tabcolsep}{4pt}
  \begin{tabular}{@{}l l l@{}}
    \toprule
    Symbol & Meaning & Range / size \\
    \midrule
    $z_t$ & part token from the front end & $\R^{192}$ \\
    $c_t,\ r_t$ & part centre (body frame), share of returns & $\R^3$, $[0,1]$ \\
    $q_t$ & observation, $\tanh(W_o\LN(z_t))$ & $(-1,1)^{48}$ \\
    $h_t$ & latent part estimate (memory state) & $(-1,1)^{48}$ \\
    $\mu_t$ & accumulated evidence mass & $[0,\mumax]$, $\mumax=8$ \\
    $\pi_t$ & position anchor & $\R^3$ \\
    $\omega_t$ & evidence weight of the current window & $[0,2)$ \\
    $\lambda_t$ & retention of the previous mass & $(0.5,0.99)$ \\
    $\gamma_t$ & mixing coefficient (weight of the past) & $[0,1)$ \\
    $\alpha_{t,s}$ & weight of window $s$ in $h_t$ & $[0,1]$, $\sum_s\alpha_{t,s}=1$ \\
    \bottomrule
  \end{tabular}
\end{table}

\subsection{\Memname}
\label{sec:memory}

The memory sits between the token pooling and the skeletal attention (\cref{fig:arch}b). It runs
independently and with shared weights for every part; we drop the part index $j$. For each part it keeps
a latent estimate $h\in\R^{48}$, a scalar evidence mass $\mu\ge0$ and a position anchor $\pi\in\R^3$.

The memory turns each token into an observation and the part evidence into two weights. At step $t$ the token is projected to an observation $q_t=\tanh(W_o\,\LN(z_t))$. A small gate network
$g$ ($5\to16\to3$ units with a SiLU nonlinearity, of whose three outputs the memory uses two) reads the
part evidence and the distance of the current part centre to the anchor,
\begin{align}
  (v_t,\ell_t) &= g\big(c_t,\, r_t,\, d_t\big),\qquad d_t=\lVert c_t-\pi_{t-1}\rVert, \label{eq:gate}\\
  \omega_t &= \clip(\Jp r_t,\,0,\,2)\;\sig(v_t), \label{eq:omega}\\
  \lambda_t &= 0.5+0.49\,\sig(\ell_t). \label{eq:lambda}
\end{align}
The factor $\Jp r_t$ equals one when the part receives the uniform share $1/\Jp$ of the returns; it is
capped at two so that a single dense window cannot dominate the state. The sigmoid factor lets the
network down-weight evidence, never amplify it. We call $\omega_t$ an \emph{evidence weight}, not a
precision: it is learned end to end and is not calibrated against any error statistic.

The update discounts the previous mass and moves the state towards the observation by a mass-weighted
average:
\begin{align}
  \tilde\mu_t &= \lambda_t\,\mu_{t-1},\qquad
  \gamma_t = \frac{\tilde\mu_t}{\tilde\mu_t+\omega_t}, \label{eq:gamma}\\
  h_t &= q_t+\gamma_t\,(h_{t-1}-q_t),\qquad
  \pi_t = c_t+\gamma_t\,(\pi_{t-1}-c_t), \label{eq:update}\\
  \mu_t &= \min(\tilde\mu_t+\omega_t,\ \mumax),\qquad \mumax=8. \label{eq:mass}
\end{align}
The state is set to zero at the start of every recording and after every gap in the frame sequence,
so that $\mu_0=0$, $\gamma_0=0$ and $h_0=q_0$. (The implementation adds $10^{-5}$ to the denominator
of $\gamma_t$; with $\mu_{t-1}=0$ this gives $\gamma_t=0$ for any $\omega_t\ge0$.) The anchor follows
the same convex interpolation as the latent state, so $\pi_t$ always lies on the segment between
$\pi_{t-1}$ and $c_t$; it only enters the gate through $d_t$.

The memory returns its correction to the token through a zero-initialised projection,
\begin{equation}
  z'_t = z_t + W_p\,(h_t-q_t),\qquad W_p\leftarrow 0\ \text{at initialisation},
  \label{eq:inject}
\end{equation}
so that before training the model is \emph{exactly} the per-window front end, and the skeletal
attention and readout operate on $z'_t$ unchanged. Note that $h_t-q_t=\gamma_t(h_{t-1}-q_t)$: when a
window carries much more evidence than the memory ($\gamma_t\to0$) the token passes through
unchanged, and the correction grows with the weight of the past.

Fixing these weights gives a constant-gain special case, which is our main baseline. With
$\omega_t\equiv1$ and $\lambda_t\equiv\lambda_j=0.5+0.49\,\sig(\theta_j)$, one learned $\theta_j$ per
part, every window counts once and each part forgets at its own rate; we call this complete temporal
module the \emph{\basename{}} (\Base{}). It keeps the same $48$-dimensional state per part, the evidence
mass with the cap $\mumax$, the restart from $\mu_0=0$ after every reset (so the first window is taken as
it is) and the zero-initialised write-back (\cref{eq:inject}). It has no gate network and therefore needs
no anchor, so its gains depend on the part and on the time since the last reset, but not on the radar
returns (\cref{prop:const}). \Ours{} adds the gate network $g$, which turns the part evidence into
$\omega_t$ and $\lambda_t$. Comparing the two separates what per-part accumulation contributes from what
evidence weighting adds (\cref{sec:evidence}).

The module adds $19{,}011$ parameters: $9{,}648$ for the observation projection (layer norm $384$,
linear $9{,}264$), $9{,}216$ for $W_p$ and $147$ for the gate network, i.e.\ $0.43\%$ of the front end.
\Base{} adds $18{,}886$: the same projections and $22$ retentions in place of the gate network.
\Cref{tab:arms} lists these totals together with that of the GRU.

The memory is causal and acts directly on part tokens, without pose-based alignment or explicit motion
compensation; it never reads a future window, and inter-part reasoning is left to the skeletal attention
that follows. By \cref{eq:alpha} below, its state is always a convex combination of observations that
were actually made.

\subsection{Analytical properties}
\label{sec:filter}

Before the cap, the update is the information form of a fading-memory filter. Reading $\mu$ as
accumulated information and $\omega_t$ as the information that the current window contributes,
\cref{eq:gamma,eq:update,eq:mass} are the update of a filter for a slowly drifting latent quantity with exponential forgetting~\cite{jazwinski1970}:
\begin{equation}
  \underbrace{\tilde\mu_t=\lambda_t\mu_{t-1}}_{\text{predict}},\qquad
  \underbrace{\mu_t=\tilde\mu_t+\omega_t,\quad
  h_t=\frac{\tilde\mu_t\,h_{t-1}+\omega_t\,q_t}{\tilde\mu_t+\omega_t}}_{\text{update}},
  \label{eq:filter}
\end{equation}
with gain $K_t=1-\gamma_t=\omega_t/(\tilde\mu_t+\omega_t)$. \Cref{app:filter} explains the
correspondence with a scalar random-walk Kalman filter whose process noise is chosen so that the
predicted information shrinks by the factor $\lambda_t$, and shows where the analogy stops. This
places the module in the Kalman family of fading-memory estimators.

The weight of every past window in the memory state is known in closed form. Unrolling \cref{eq:update} from the last reset gives
\begin{equation}
  h_t=\sum_{s=0}^{t}\alpha_{t,s}\,q_s,\qquad
  \alpha_{t,s}=(1-\gamma_s)\prod_{u=s+1}^{t}\gamma_u,
  \label{eq:alpha}
\end{equation}
with $\alpha_{t,s}\ge0$ and $\sum_{s}\alpha_{t,s}=1$ because $\gamma_0=0$ (\cref{prop:convex} in
\cref{app:derivations}). Every memory state is therefore a convex combination of the part's own past
observations, and the weight that each past window receives is available in closed form at inference
time, at the cost of one running product. The same weights apply to the anchor, $\pi_t=\sum_s
\alpha_{t,s}c_s$. A GRU on the same tokens admits no such decomposition; its dependence on past inputs
can only be estimated, e.g.\ by finite differences or path integrals~\cite{sundararajan2017ig}. The cap
in \cref{eq:mass} changes only the mass, not the form of \cref{eq:alpha}; \cref{sec:discussion}
discusses how $\alpha_{t,s}$ is used.

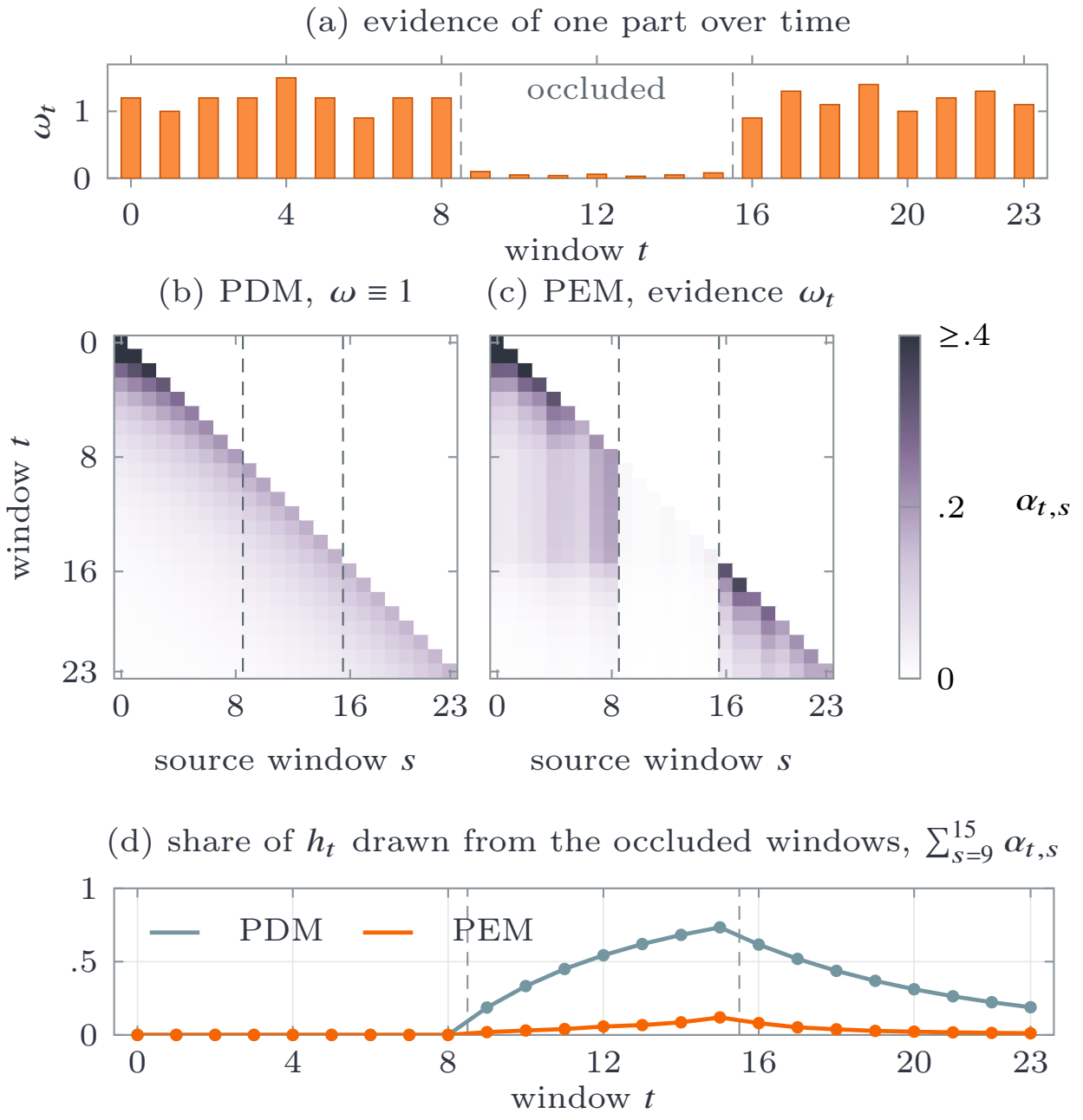
\begin{figure}[t]
  \centering
  \input{figures/fig_attr}
  \caption{Exact attribution weights on a synthetic sequence (illustrative; $\lambda=0.85$,
  $\mumax=8$). \textbf{(a)}~Evidence weight of one part; windows $9$--$15$ are occluded.
  \textbf{(b,c)}~Weight $\alpha_{t,s}$ of source window $s$ in the state at time $t$ (\cref{eq:alpha});
  each row sums to one and the upper triangle (future windows) is empty by causality. With the constant
  gain of \Base{} the state absorbs the occluded windows; with the evidence weights of \Ours{} it skips them.
  \textbf{(d)}~Share of the state drawn from the occluded windows.}
  \label{fig:attr}
\end{figure}

\Cref{fig:attr} makes the decomposition concrete on a synthetic sequence in which one part receives
almost no returns for seven windows. With the same retention $\lambda=0.85$, \Base{} keeps writing the
uninformative tokens of these windows into its state, where they make up $73\%$ at the last occluded
window. With their small evidence weights, \Ours{} carries the state across the gap instead ($12\%$) and
shifts back to fresh observations as soon as returns reappear. The example is computed exactly from
\cref{eq:gamma,eq:mass} and only illustrates what the weights mean; \cref{sec:evidence} measures the same
shares on real sequences in which the returns of a limb are masked.

The weight of a window decays at least geometrically with its age, because the mixing coefficient is
bounded away from one whenever the part is observed: with $\mu_t\le\mumax$ and $\omega_t$ bounded,
$\gamma_t\le\mumax\lambda_t/(\mumax\lambda_t+\omega_t)$. \Cref{app:memory-length} derives the fixed point
$\mu^\star=\omega/(1-\lambda)$ of the uncapped mass under constant gains, the resulting steady-state
coefficient $\gamma^\star=\lambda$ (or $\gamma^\star=\lambda\mumax/(\lambda\mumax+\omega)$ when the cap
is active) and the effective number of windows $(1+\gamma^\star)/(1-\gamma^\star)$ that the state
averages over.

\subsection{Training and streaming inference}
\label{sec:training}

Training has two stages. Stage~1 trains the per-window front end from scratch for $12$ epochs and selects the epoch with the
lowest validation World MVE. Stage~2 starts every temporal variant from the same Stage-1 weights and
trains all parameters for $16$k steps with AdamW~\cite{loshchilov2019adamw} (learning rate
$3\times10^{-4}$, $100$ warm-up steps, cosine decay, weight decay $0.01$, gradient-norm clip $5$,
effective batch $128$). A batch consists of $8$ clips of $16$ consecutive windows from one recording
without frame gaps; the memory runs causally over each clip and the body losses (world and local vertices, translation and
pelvis position with weight $1$, root and body rotations with weights $1/22$ and $21/22$) are applied to every window of the clip.
Checkpoints are evaluated every $2$k steps and the one with the lowest validation World MVE is kept.

At test time the model runs as a stream (``T16''): each output may use only the $16$ most recent
windows, the state is reset at the start of every recording and at every gap, and no future window is
ever read. Because the recurrence is $O(1)$ per step, a stream carries a fixed per-person state:
$4{,}576$\,B in our implementation, which also holds an auxiliary buffer that the update does not read;
the update itself needs $22\times(48+3+1)$ numbers, i.e.\ $2{,}464$\,B with $h$ in BF16 and $\pi,\mu$ in
FP32. The streaming recursion reproduces the offline causal computation exactly
(\cref{app:streaming}). Memory-free models are evaluated window by window.

%% file: figures/fig_arch.tex
\includegraphics{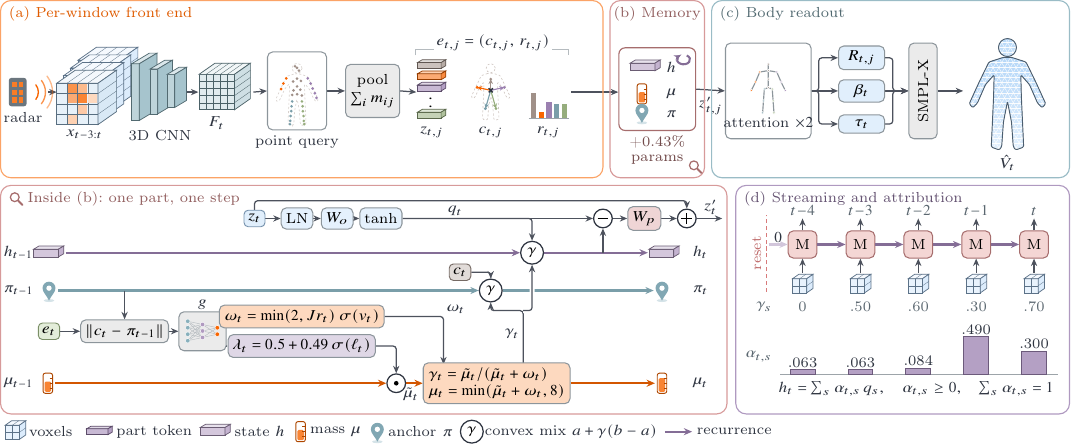}

%% file: figures/fig_attr.tex
\includegraphics{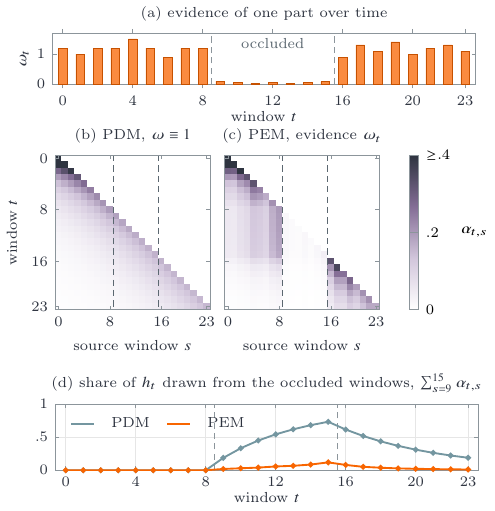}

%% file: sections/04_protocol.tex
\section{Experimental Protocol}
\label{sec:protocol}

\subsection{Data and metrics}
\label{sec:data}

We use the radar-tensor modality of M4Human~\cite{m4human} and its three official benchmarks:
S1 (random split of recordings), S2 (unseen subjects) and S3 (unseen actions). \Cref{tab:splits}
lists the number of windows after removing windows flagged as invalid by the benchmark. Each window
is labelled with a SMPL-X body; we report all errors for the last frame of the window.

\begin{table}[t]
  \centering
  \caption{Windows per official split after removing invalid windows.}
  \label{tab:splits}
  \footnotesize
  \begin{tabular}{@{}l l S[table-format=6.0] S[table-format=5.0] S[table-format=6.0]@{}}
    \toprule
    Split & Held-out factor & {Train} & {Val} & {Test} \\
    \midrule
    S1 & none (random)  & 495506 & 33811 & 131806 \\
    S2 & subject        & 493925 & 33987 & 133211 \\
    S3 & action         & 488947 & 39959 & 132217 \\
    \bottomrule
  \end{tabular}
\end{table}

We report eight metrics, averaged over windows and defined in \cref{app:metrics}; all errors are in
millimetres unless stated otherwise. \emph{World MVE}, the mean per-vertex error of the posed mesh in the
world frame, is the primary metric. World MJE uses $22$ joints regressed from both meshes, TE is the
error of the SMPL-X translation, Local MVE removes each mesh's own translation and so isolates pose and
shape, MRE is the mean geodesic error of the $21$ non-root joint rotations in degrees, and PA-MVE and
PA-MJE follow a similarity alignment~\cite{umeyama1991}. \emph{Distal MVE} is the Local MVE on the
vertices of the ankles, feet and wrists, where radar evidence is sparsest.

\begin{figure}[t]
  \centering
  \input{figures/fig_modules}
  \caption{The four temporal modules at the same insertion point, for one part and one step. All
  memories write back through the same zero-initialised residual $z'_t=z_t+W_p(h_t-q_t)$. \Base{} uses
  the update of \cref{eq:gamma,eq:update,eq:mass} with $\omega\equiv1$ and a learned, input-independent
  retention per part; the GRU receives the same token and evidence as \Ours{} but learns its gates
  freely; \Ours{} derives $\omega_t$ and $\lambda_t$ from the part evidence.}
  \label{fig:modules}
\end{figure}
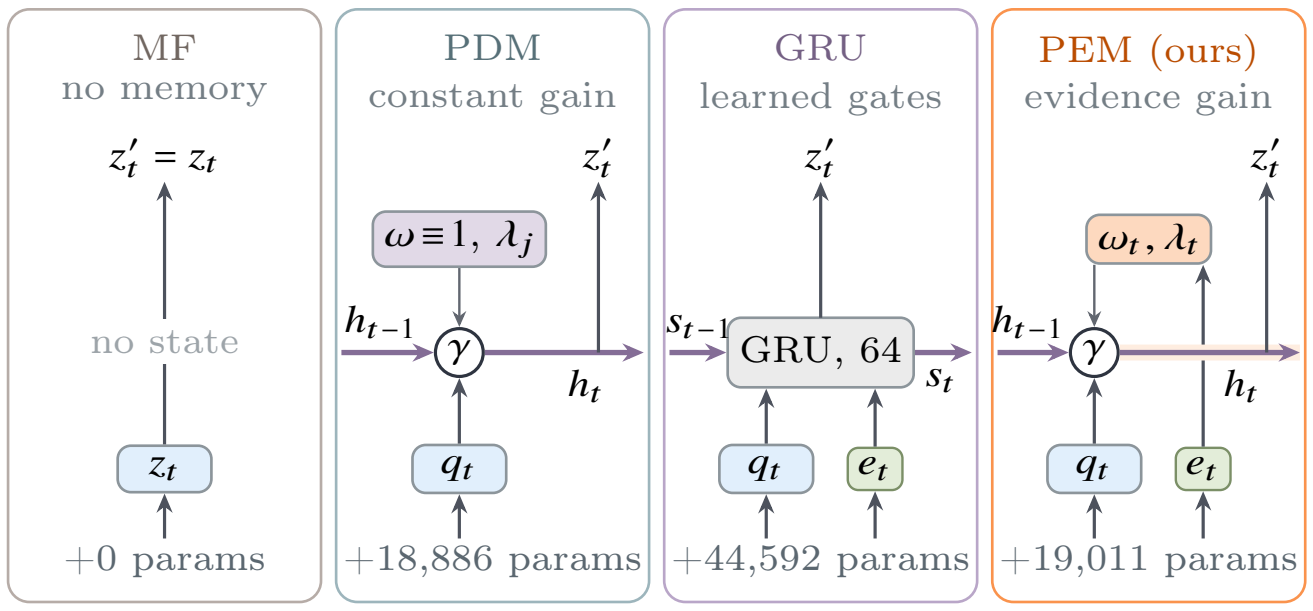

\subsection{Compared models}
\label{sec:arms}

All temporal variants share the per-window front end of \cref{sec:frontend} and differ only in the
module inserted between token pooling and skeletal attention (\cref{tab:arms,fig:modules}).
\begin{itemize}
  \item \textbf{\MF{} (memory-free).} The Stage-1 front end trained for the same $16$k Stage-2 steps on the
  same clips, without a temporal module. It controls for the additional training that every memory
  variant receives.
  \item \textbf{\Base{} (constant gain).} The \basename{} of \cref{sec:memory} ($\omega_t\equiv1$, one
  learned retention per part). It separates evidence weighting from per-part accumulation.
  \item \textbf{GRU.} A gated recurrent unit~\cite{cho2014gru} with $64$ hidden units per part, fed
  with the same observation $q_t$ and the part evidence $(c_t,r_t)$, and the same zero-initialised
  write-back.
  \item \textbf{\Ours{} (ours).} The \memname{} of \cref{sec:memory}.
\end{itemize}

\begin{table}[t]
  \centering
  \caption{Temporal modules compared at the same insertion point. Parameter counts are additions to
  the $4{,}446{,}907$-parameter front end.}
  \label{tab:arms}
  \footnotesize
  \setlength{\tabcolsep}{3.5pt}
  \begin{tabular}{@{}l l l S[table-format=5.0]@{}}
    \toprule
    Arm & Observation weight & Retention & {Added params} \\
    \midrule
    \MF{}  & ---                         & ---                    & 0 \\
    \Base{} & $\omega\equiv1$         & learned $\lambda_j$    & 18886 \\
    GRU & implicit (gates)            & implicit (gates)       & 44592 \\
    \Ours{} & $\omega_t$, \cref{eq:omega} & $\lambda_t$, \cref{eq:lambda} & 19011 \\
    \bottomrule
  \end{tabular}
\end{table}

\subsection{Locked protocol}
\label{sec:lock}

\begin{figure}[t]
  \centering
  \resizebox{\columnwidth}{!}{\input{figures/fig_protocol}}
  \caption{The locked protocol. On S3 all four arms are trained from the same Stage-1 weights of each
  seed; on S1 and S2 the part-evidence memory is compared with the Stage-1 front end of the same seed.
  Checkpoints are selected on validation only; each official test set is then evaluated once for all
  models with T16 streaming, and differences are reported with recording-level paired bootstrap
  intervals. $\times$3: three seeds.}
  \label{fig:protocol}
\end{figure}
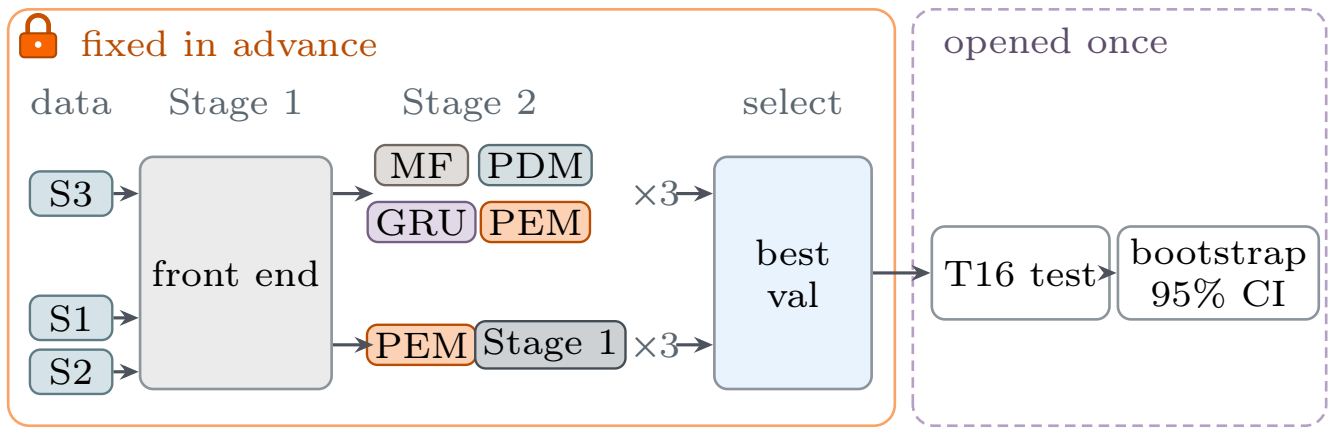

The protocol, including the arms, the seeds, the checkpoint-selection rule, the primary metric and the
statistical analysis, was fixed in a signed lock file before any official test set was opened for this
study. \Cref{fig:protocol} summarises the protocol. 

Only the S3 matrix measures the net effect of the memory. On S3 we train all four arms with three
seeds ($12$ runs). On S1 and S2 we train \Ours{} with three seeds and compare it with the Stage-1 front
end of the same seed; this comparison includes the $16$k additional Stage-2 steps, and the S3 matrix gives the net effect of the memory. Four analyses lie outside the lock: the mmBody study (\cref{sec:mmbody-protocol}) and, on the S3 validation set, a
comparison with residual blocks without memory (\cref{sec:s3}), a stress test (\cref{sec:evidence}) and an
analysis of the radar returns near the joints (\cref{app:returns}); 

Within each seed, all arms start from the same Stage-1 weights and use the same
step count, clip order, optimiser schedule and checkpoint-selection rule (lowest validation World MVE
among checkpoints every $2$k steps). No hyperparameter of any arm was tuned on a test set.

Every test set was constructed and scored exactly once for all models of
the split, with the selected checkpoints and the T16 streaming protocol of \cref{sec:training}; no
checkpoint was selected or changed after an opening. All ground-truth labels, for validation and test
alike, are produced by the same exact label pipeline.

We report per-seed values and the mean and standard deviation over seeds. For
paired comparisons we report the difference \emph{comparator minus \Ours{}} (positive values favour
\Ours{}) with a $95\%$ percentile interval from a paired cluster bootstrap that resamples recordings
with replacement ($2{,}000$ replicates, fixed seed)~\cite{efron1993bootstrap}. Recordings, not windows,
are the resampling unit, because consecutive windows of a recording are strongly correlated. The
interval reflects variation over recordings for the given trained models, not over training seeds;
the seed spread is reported separately.

For context we list results that other methods report on the same
splits. They were obtained under their authors' protocols, some with a camera teacher during training
or a long causal state at test time, and were not reproduced by us.

\subsection{Second benchmark: mmBody}
\label{sec:mmbody-protocol}

To test whether the memory carries over to another sensor and another radar representation, we repeat
the study on mmBody~\cite{mmbody} with the same arms, seeds and statistics.

mmBody provides radar point clouds of a commercial imaging radar, with SMPL-X bodies fitted to optical
motion capture. We train on the $20$ sequences of the two laboratory scenes ($39{,}892$ frames) and test
on the official test set: two recordings in each of seven scenes, namely the two laboratories, a
furnished room, rain, smoke, poor lighting and a radar covered by occluding materials ($14$ recordings,
$28{,}109$ frames). Training contains only laboratory recordings, and only the test subjects of the
second laboratory also appear in training~\cite{mmbody}.

The point clouds are converted to the input shape of M4Human, so the model is used without change: the
returns of the current and the three preceding frames (zero-padded at the start of a recording) are
accumulated, with a clipped and log-compressed intensity, on a $48\times48\times24$ grid that spans
$3.2$\,m on each axis around the ground-truth pelvis of the current frame.

Published mmBody results select the radar returns with ground-truth information in one of two ways.
mmDiff~\cite{mmdiff} keeps the returns within $\pm1.6$\,m of the ground-truth pelvis on each axis
(\emph{pelvis crop}, our grid). The dataset paper uses boxes derived from the ground-truth
skeleton~\cite{mmbody}, and the public AdaptiveFusion code~\cite{adaptivefusion} keeps only the returns
inside the axis-aligned box of the $22$ ground-truth joints, enlarged by $0.2$\,m on every side
(\emph{joint box}); this box follows the posture and keeps $71.3\%$ of the returns in the pelvis cube on
the test set. We report both, using the box of the current frame for all four frames of a window. Both
crops use ground truth at test time, so neither measures the localisation of a person in free space.

Training follows the M4Human recipe with shorter schedules. With the pelvis crop we train the Stage-1
front end and the four arms of \cref{sec:arms}, with the joint box the front end and \Ours{} from
scratch, all with the three seeds of the M4Human study. Stage~1 runs for $12$ epochs (learning rate
$5\times10^{-4}$) and Stage~2 for $6$ epochs of $16$-frame clips (about $1{,}860$ steps, learning rate
$3\times10^{-4}$), otherwise as in \cref{sec:training}. mmBody has no validation split, so every run
keeps its final checkpoint, and no setting was tuned on the test set.

Each test recording is processed in consecutive blocks of $16$ frames with a reset at the start of
every block, so an output uses $1$ to $16$ windows of context. We report MPVE over the $10{,}475$ SMPL-X
vertices, as computed by the public AdaptiveFusion code, and MPJPE over the $22$ body joints, after
subtracting from each mesh its own pelvis joint and without rotation or scale alignment. Errors are
averaged over all test frames and then over seeds, and paired intervals resample the $14$ test
recordings. Published mmBody results are given in centimetres with one decimal; converted to
millimetres, they carry a rounding error of up to $0.5$\,mm.

%% file: figures/fig_modules.tex
\includegraphics{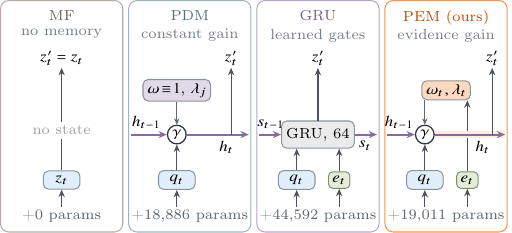}

%% file: figures/fig_protocol.tex
\includegraphics{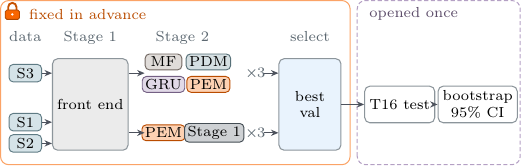}

%% file: sections/05_results.tex
\section{Results}
\label{sec:results}

We first compare \Ours{} with published radar methods (\cref{sec:main-results}), then isolate the two
sources of its gain, per-part accumulation (\cref{sec:s3}) and evidence weighting (\cref{sec:evidence}),
and finally report its cost (\cref{sec:efficiency}).

\subsection{Comparison with published methods}
\label{sec:main-results}

\begin{table*}[t]
  \centering
  \caption{Official M4Human test sets (radar tensor input). Errors in mm, MRE in degrees; lower is
  better. Published results are reproduced from the respective papers and were obtained under their
  authors' protocols. Ours: mean over three seeds, T16 causal streaming; each test set was opened once
  for all models of this study. The lowest error in each column is set in bold.}
  \label{tab:main}
  \footnotesize
  \setlength{\tabcolsep}{3.2pt}
  \begin{tabular}{@{}l c cccc c cccc c cccc@{}}
    \toprule
    & & \multicolumn{4}{c}{S1 (random)} & & \multicolumn{4}{c}{S2 (unseen subjects)} & & \multicolumn{4}{c}{S3 (unseen actions)} \\
    \cmidrule{3-6}\cmidrule{8-11}\cmidrule{13-16}
    Method & Input & MVE & MJE & MRE & TE & & MVE & MJE & MRE & TE & & MVE & MJE & MRE & TE \\
    \midrule
    mmMesh~\cite{mmmesh}            & RPC & 132.7 & 112.1 & 11.8 & 70.4 && 170.1 & 147.9 & 16.0 & 100.0 && 173.8 & 146.9 & 16.4 & 91.8 \\
    P4Transformer~\cite{p4transformer} & RPC & 89.5 & 76.6 & 9.2 & 48.6 && 140.8 & 125.2 & 15.0 & 86.4 && 147.8 & 126.4 & 16.1 & 78.4 \\
    mmBaT~\cite{mmbat}               & RPC & --- & --- & --- & --- && 159.3 & 138.3 & 16.4 & 91.8 && 169.0 & 143.4 & 17.0 & 88.4 \\
    RT-Pose~\cite{rtpose}            & RT  & 100.7 & 87.0 & 9.9 & 56.7 && 148.1 & 131.2 & 15.3 & 93.9 && 152.8 & 131.0 & 16.0 & 84.6 \\
    RETR~\cite{retr}                 & RT  & 97.1 & 81.8 & 9.1 & 50.4 && 169.7 & 148.6 & 16.3 & 100.1 && 163.1 & 138.3 & 16.6 & 85.4 \\
    RT-Mesh~\cite{m4human}           & RT  & 90.9 & 77.2 & 9.6 & 47.6 && 135.1 & 120.2 & 14.9 & 86.1 && 143.1 & 122.0 & 15.6 & 76.0 \\
    Two-stage~\cite{warwick}         & RT  & --- & --- & --- & --- && 128.5 & 116.0 & 14.3 & 86.9 && 130.1 & 110.1 & 15.5 & 73.9 \\
    RaStream, spatial~\cite{rastream} & RT  & 84.27 & 71.2 & 9.0 & 45.4 && --- & --- & --- & --- && --- & --- & --- & --- \\
    RaStream, streaming$^{\ddagger}$~\cite{rastream} & RT & 72.05 & --- & --- & --- && --- & --- & --- & --- && --- & --- & --- & --- \\
    RadarDINO$^{\dagger}$~\cite{radardino} & RT & 62.5 & 52.6 & 9.0 & \textbf{33.3} && 120.0 & 108.2 & 14.2 & 82.2 && 111.6 & 94.6 & 14.9 & 61.9 \\
    \midrule
    \input{tables/main_rows.tex} 
    \bottomrule
  \end{tabular}\\[2pt]
  \parbox{\textwidth}{\scriptsize RPC: radar point cloud; RT: radar tensor.
  $^{\dagger}$Uses a synchronised RGB foundation-model teacher during training (S3 with random
  initialisation: 120.65\,mm MVE). $^{\ddagger}$Long causal state across windows. The Stage-1 front end
  and \Ours{} differ by the memory \emph{and} by $16$k additional training steps. \MF{} is the front end
  trained for the same $16$k steps without memory; it was trained on S3 only, where it isolates the net
  effect of the memory (\cref{tab:s3}).}
\end{table*}

\begin{figure*}[t]
  \centering
  \resizebox{\textwidth}{!}{\input{figures/fig_sota}}
  \caption{Comparison with published radar-only results on both benchmarks. \textbf{(a)}~World MVE on the
  three official M4Human test sets for every row of \cref{tab:main} (a missing marker means the method
  reports no result on that split); published results were obtained under their authors' protocols.
  Dashed lines and arrows: \Ours{} minus the best published result, which on all three splits is
  RadarDINO, trained with an RGB foundation-model teacher. \textbf{(b)}~mmBody test set with the joint-box
  crop of AdaptiveFusion: MPVE and MPJPE per scene for AdaptiveFusion (radar input; published in cm and
  converted) and \Ours{} (mean of three seeds); the number above each pair is \Ours{} minus AdaptiveFusion
  (green: \Ours{} lower, red: higher). With the pelvis crop of mmDiff, \Ours{} reaches \mbPV{}\,mm MPVE and
  \mbPJ{}\,mm MPJPE. RPC: radar point cloud; RT: radar tensor. All values are those of
  \cref{tab:main,tab:mmbody}.}
  \label{fig:sota}
\end{figure*}
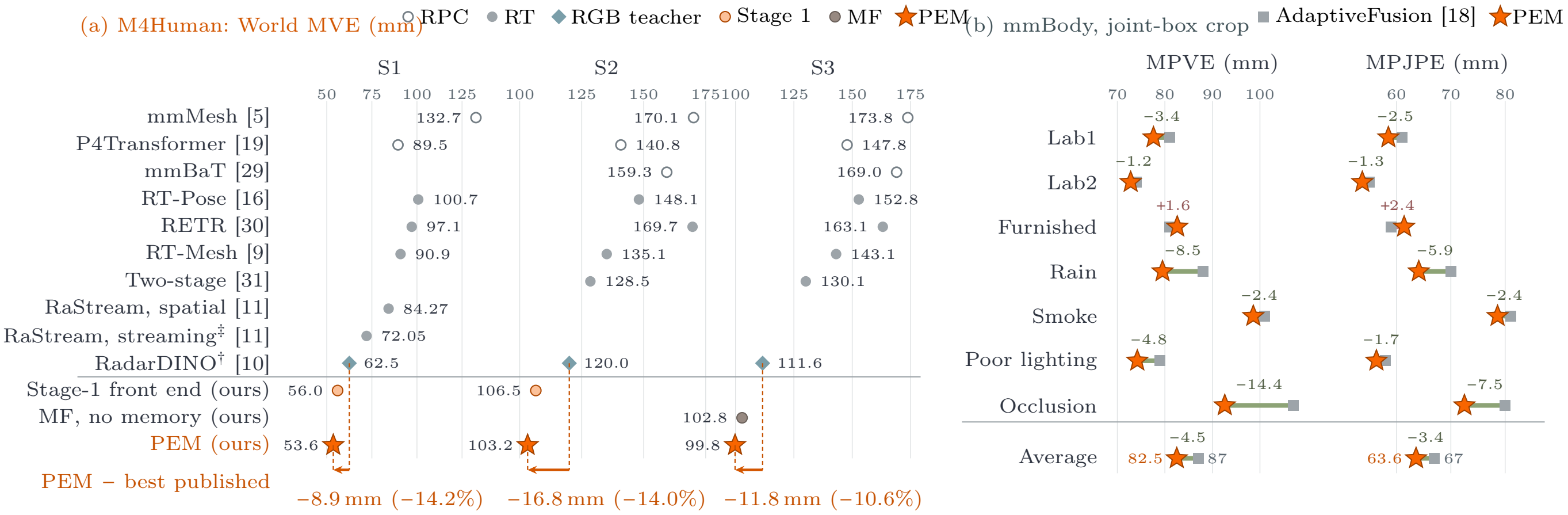

\Ours{} reaches the lowest errors of all published radar-only methods on both benchmarks. On the three
official M4Human test sets, it has the lowest vertex, joint and rotation errors in \cref{tab:main}. With three seeds and T16 streaming it reaches a World MVE of
$53.6$, $103.2$ and $99.8$\,mm on S1, S2 and S3 (\cref{fig:sota}(a)). These are the lowest MVE, MJE and
MRE values in the table on all three splits, including those of RadarDINO~\cite{radardino}, which uses
an RGB foundation-model teacher during training ($62.5$, $120.0$ and $111.6$\,mm); RadarDINO has the
lower TE on S1 ($33.3$ vs.\ $33.8$\,mm). The published results come from
each method's own training recipe and, in one case, from a long causal state at test time.

The per-window front end carries much of this margin: its Stage-1 version reaches $56.0$ and
$106.5$\,mm on S1 and S2, and \Ours{} lowers these by a further $2.45$ ($95\%$ CI $2.36$--$2.53$) and
$3.34$\,mm ($3.04$--$3.64$). This step also includes $16$k additional training steps, so the following
subsections isolate the memory: \cref{sec:s3} compares four temporal modules on one shared front end, and
\cref{sec:evidence} examines what evidence weighting adds.

\begin{table*}[t]
  \centering
  \caption{mmBody test set (radar point clouds; seven scenes, $28{,}109$ frames). MPJPE ($22$ joints) and
  MPVE ($10{,}475$ vertices) in mm after centring each mesh at its own pelvis joint; lower is better.
  Crop: the ground-truth information used to select the radar returns (\cref{sec:mmbody-protocol}).
  Ours: mean over three seeds; Avg.: over all test frames. Published values are reported in cm with one
  decimal and converted here. Bold: the lower of the two joint-box rows.}
  \label{tab:mmbody}
  \footnotesize
  \setlength{\tabcolsep}{4pt}
  \begin{tabular}{@{}l l l ccccccc c c@{}}
    \toprule
    Method & Crop & Metric & Lab1 & Lab2 & Furnished & Rain & Smoke & \makecell{Poor\\lighting} & Occlusion && Avg. \\
    \midrule
    \input{tables/mmbody_rows.tex} 
    \bottomrule
  \end{tabular}\\[2pt]
  \parbox{\textwidth}{\scriptsize $^{\ast}$Authors' protocol, whose alignment is not stated; listed for
  reference. $^{\dagger}$$17$ joints, not directly comparable with our $22$-joint MPJPE; mmDiff reports
  no MPVE. AdaptiveFusion: a single network trained on combinations of camera, depth and radar inputs,
  evaluated with radar alone.}
\end{table*}

\begin{figure*}[t]
  \centering
  \input{figures/fig_qual}
  \caption{Reconstructions of \Ours{} (orange, training seed $20261202$) on the S3 test set against the
  ground truth (blue). The ground truth is drawn semi-transparent, so it shows through where it lies in
  front of the prediction, and the parts that the prediction misses appear in blue. Each window is
  centred on its ground-truth pelvis and seen from the side of the sensor, turned by $20^\circ$.
  \textbf{(a)}~One window for each of the ten actions that S3 holds out from training, all at one
  metric scale. The recording was drawn with a fixed random seed and the window is its middle one, both
  chosen before rendering and without reference to errors. \textbf{(b)}~Six windows of one moving action
  (walk in curves), six frames apart, laid out along a time axis: the orange bodies are the predictions
  at the six windows, and the translucent blue trail sweeps the ground truth of every frame from $t$ to
  $t{+}30$, each over its own stretch of the axis, like a long exposure; no pose is interpolated. The
  spacing along the axis is for display; the change of heading is as recorded.}
  \label{fig:qual}
\end{figure*}
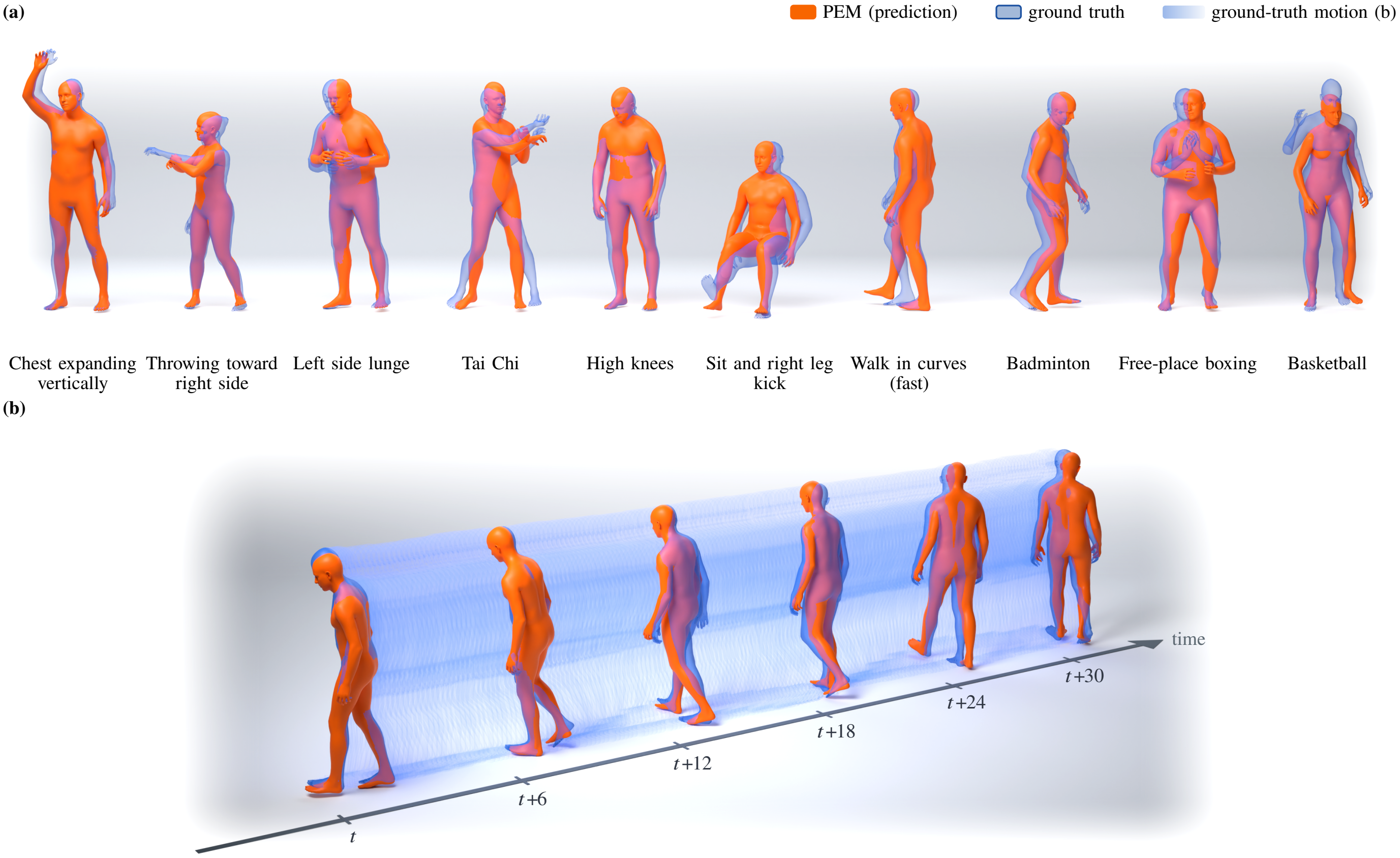

On mmBody, \Ours{} is also below the strongest published radar result under the same crop
(\cref{tab:mmbody}; \cref{fig:sota}(b) compares the joint-box rows scene by scene). With the joint box
of AdaptiveFusion~\cite{adaptivefusion}, \Ours{} reaches $82.55\pm0.51$\,mm MPVE and
$63.62\pm0.22$\,mm MPJPE, against $87$ and $67$\,mm. Every seed lies below the rounding interval of the
published values ($81.96$--$82.88$ and $63.43$--$63.86$\,mm), and the margin persists with equally
weighted scenes ($82.55$ and $63.59$\,mm) and with MPJPE centred at the mid-point of joints $2$ and $3$,
as in the running average of the AdaptiveFusion code ($64.05\pm0.21$\,mm). \Ours{} is lower in six of the
seven scenes on both metrics, by $1.2$--$14.4$\,mm MPVE, most under occlusion ($14.4$\,mm) and rain
($8.5$\,mm); in the furnished room AdaptiveFusion is lower by $1.6$\,mm MPVE and $2.4$\,mm MPJPE.

The crop used to select the radar returns changes the mmBody errors by several millimetres. For \Ours{}
the joint box lowers MPVE by $5.85$\,mm ($95\%$ CI $3.88$--$8.13$) and MPJPE by $3.61$\,mm
($1.69$--$5.89$) relative to the pelvis crop. The model has to be trained with the crop it is evaluated
with: the pelvis-crop model evaluated with the joint box is worse than with its own crop ($91.54$ vs.\
$88.40$\,mm MPVE). Under the pelvis crop of mmDiff, \Ours{} reaches $67.23$\,mm MPJPE and $88.40$\,mm
MPVE; mmDiff reports $68.08$\,mm MPJPE on a different set of $17$ joints, which we do not compare
directly. Published comparisons on mmBody therefore have to state which crop they use.

The reconstructions in \cref{fig:qual} show where the remaining errors lie. The torso follows the ground
truth in most windows; the visible deviations are mainly at the limbs, the arms in throwing, Tai Chi and
basketball and the legs in the seated kick and badminton, in line with a Distal MVE about twice the
Local MVE on S3 (\cref{tab:full}).

\subsection{Per-part accumulation lowers the error}
\label{sec:s3}

\begin{table}[t]
  \centering
  \caption{Controlled comparison on the S3 test set (unseen actions). All four arms start from the same
  Stage-1 weights of each seed and are trained for the same $16$k steps; they differ only in the temporal
  module. World MVE: mean $\pm$ std over three seeds (per-seed values in \cref{fig:s3res}). Paired differences are averaged over seeds, with $95\%$ recording-level
  cluster-bootstrap intervals ($199$ recordings, $2{,}000$ replicates).}
  \label{tab:s3}
  \footnotesize
  \setlength{\tabcolsep}{2.5pt}
  \renewcommand{\arraystretch}{0.95}
  \begin{tabular}{@{}l cccc@{}}
    \toprule
    & \makecell{\MF{}\\[-1pt]{\scriptsize no memory}} & \makecell{GRU\\[-1pt]{\scriptsize learned gates}} & \makecell{\Base{}\\[-1pt]{\scriptsize constant gain}} & \makecell{\textbf{\Ours{}}\\[-1pt]{\scriptsize evidence gain}} \\
    \midrule
    \input{tables/s3_rows.tex} 
    \bottomrule
  \end{tabular}
\end{table}

\begin{figure}[t]
  \centering
  \input{figures/fig_s3res}
  \caption{Controlled comparison on the S3 test set. \textbf{(a)}~World MVE of each arm; grey lines join
  the arms of one seed, which share their Stage-1 weights (markers distinguish the seeds), and
  diamonds show mean $\pm$ std over seeds. \textbf{(b)}~Paired difference \emph{comparator $-$ \Ours{}}
  with $95\%$ recording-level cluster-bootstrap intervals; positive values favour \Ours{}.}
  \label{fig:s3res}
\end{figure}
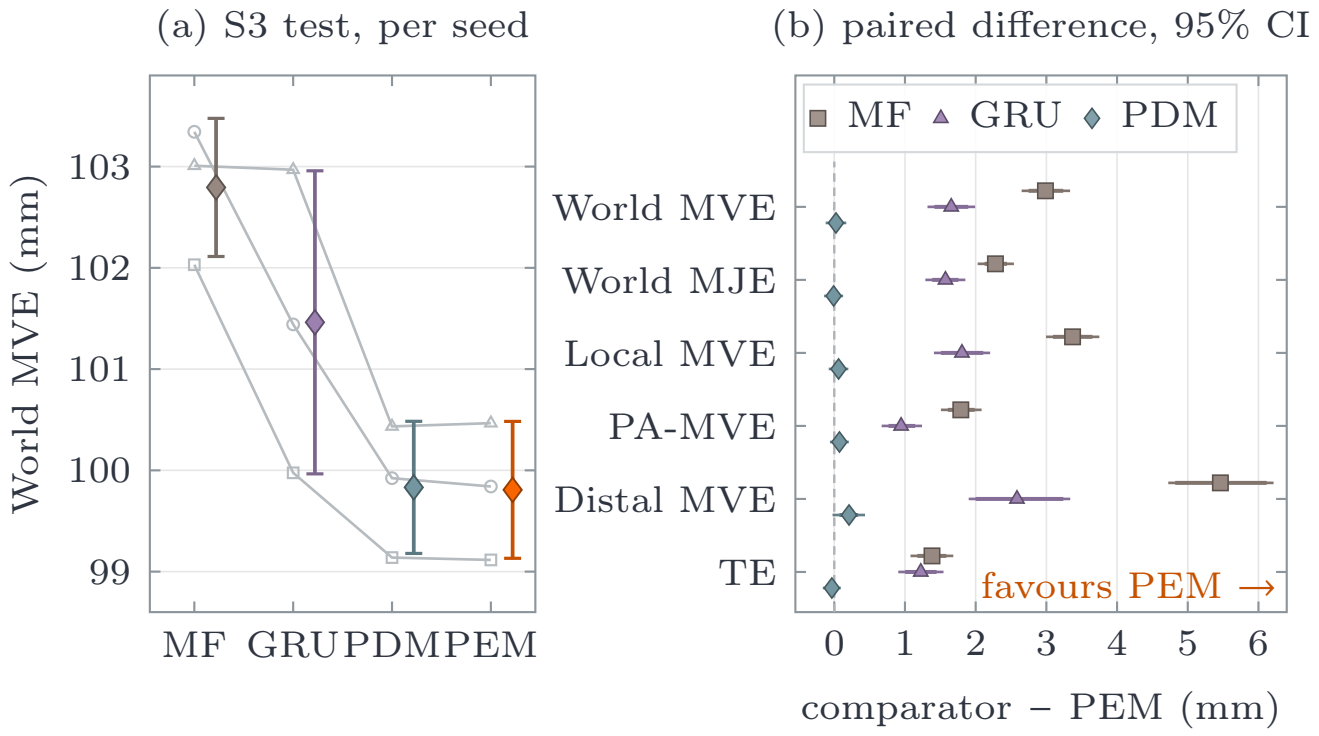

The controlled comparison on S3 isolates the temporal module (\cref{tab:s3,fig:s3res}): the four arms
share the Stage-1 weights of each seed and the $16$k training steps and differ only in the module.
\Ours{} against \MF{} measures per-part accumulation, and \Ours{} against the GRU compares a structured
update with an unconstrained recurrence of more than twice the size at the same insertion point. \Ours{}
against \Base{}, which is our update with time-invariant gates (\cref{prop:const}), measures evidence
weighting and is reported in \cref{sec:evidence}.

Per-part accumulation lowers World MVE by $2.99$\,mm ($95\%$ CI $2.75$--$3.24$) relative to \MF{}, which
received the same additional training without a temporal module. The difference is positive for each
seed ($2.54$--$3.50$\,mm) and for each of the eight metrics of \cref{tab:full}, and it is largest on the
distal vertices ($5.46$\,mm).

\begin{table}[t]
  \centering
  \caption{Memory-free residual blocks on the S3 validation set. Static-$w$: a residual block
  with $w$ hidden units that sees the current part token and its evidence but no earlier window. World
  MVE in mm. Final: step $16$k, mean $\pm$ std over three seeds. Selected: checkpoint with the lowest
  validation error, as in \cref{tab:s3}; mean over seeds. $\Delta$: final-step difference \emph{arm $-$
  \Ours{}} averaged over seeds, with $95\%$ intervals from $2{,}000$ paired draws over $60$ recordings.}
  \label{tab:static}
  \footnotesize
  \setlength{\tabcolsep}{3pt}
  \begin{tabular}{@{}l r c c c@{}}
    \toprule
    Arm & Added params & Final & Selected & $\Delta$ final ($95\%$ CI) \\
    \midrule
    \input{tables/static_rows.tex} 
    \bottomrule
  \end{tabular}
\end{table}

The gain comes from the memory, not from the parameters it adds. To separate the two, we trained two
residual blocks without memory at the same insertion point (\cref{tab:static}). Each passes the current
part token and its evidence summary through a two-layer perceptron shared across parts, whose output
layer starts at zero, and adds the result to the token. It therefore sees the same inputs as \Ours{}, but
no earlier window. With $47$ hidden units the block has $18{,}867$ parameters, about as many as \Ours{};
with $487$ hidden units it has $190{,}027$, ten times as many. Both start from the same Stage-1 weights
as the other arms and are trained for the same $16$k steps with the same clip order and seeds. Because
the S3 validation set ($60$ recordings) also selects the checkpoints, the final step is the primary
endpoint.

Neither block reproduces the gain. At the final step both lower World MVE by only $0.03$\,mm relative to
\MF{}, with intervals that contain zero ($-0.03$ to $0.11$ and $-0.01$ to $0.09$\,mm) and seeds of both
signs, and the tenfold block differs from the small one by $0.002$\,mm. \Ours{} is $2.50$\,mm more
accurate than either block ($95\%$ CI $2.19$--$2.83$ and $2.18$--$2.85$), by $2.41$--$2.58$\,mm in each
seed, and with the selected checkpoints the differences are $2.27$ and $2.31$\,mm. The other arms keep
the order they have on the test set. A larger per-window correction of the part token therefore does
not replace the context of earlier windows.

\begin{table}[t]
  \centering
  \caption{Eight metrics of our models on the official test sets (mean over three seeds). MRE in degrees, all other errors in mm.
  Distal: Local MVE on ankle, foot and wrist vertices.}
  \label{tab:full}
  \footnotesize
  \setlength{\tabcolsep}{2.4pt}
  \begin{tabular}{@{}ll cccccccc@{}}
    \toprule
    & Model & \rotatebox{70}{World MVE} & \rotatebox{70}{World MJE} & \rotatebox{70}{MRE ($^\circ$)} & \rotatebox{70}{TE}
      & \rotatebox{70}{Local MVE} & \rotatebox{70}{PA-MVE} & \rotatebox{70}{PA-MJE} & \rotatebox{70}{Distal MVE} \\
    \midrule
    \input{tables/full_rows.tex} 
    \bottomrule
  \end{tabular}
\end{table}

The structured update is also more accurate than the GRU, by $1.65$\,mm ($1.42$--$1.90$) in World MVE
and by $2.58$\,mm ($2.00$--$3.24$) in Distal MVE, with $43\%$ of its added parameters. The difference is
positive for each seed ($0.86$--$2.50$\,mm), and the seed spread of the GRU is more than twice that of
\Ours{} ($1.50$ vs.\ $0.68$\,mm).

The same ordering holds on mmBody, which was recorded with a different radar (\cref{tab:mmbody-abl},
pelvis crop). \Ours{} lowers MPVE by $1.10$\,mm ($0.85$--$1.39$) relative to \MF{} and by $1.29$\,mm
($0.89$--$1.91$) relative to the GRU. The difference to \MF{} is positive in each of the seven scenes for
each seed and is largest under occlusion ($2.02$\,mm).

\begin{table}[t]
  \centering
  \caption{Controlled comparison on mmBody (pelvis crop). All arms start from the Stage-1 weights of the
  same seed and are trained for the same six epochs. Errors: mean $\pm$ std over three seeds. Right:
  paired MPVE difference \emph{comparator $-$ \Ours{}} with $95\%$ recording-level cluster-bootstrap
  intervals ($14$ recordings, $2{,}000$ replicates); positive values favour \Ours{}.}
  \label{tab:mmbody-abl}
  \footnotesize
  \setlength{\tabcolsep}{3pt}
  \begin{tabular}{@{}l c c c@{}}
    \toprule
    Arm & MPJPE (mm) & MPVE (mm) & $\Delta$MPVE (mm) \\
    \midrule
    \input{tables/mmbody_abl_rows.tex} 
    \bottomrule
  \end{tabular}
\end{table}

\begin{figure*}[t]
  \centering
  \input{figures/fig_joints}
  \caption{Per-joint World error difference \emph{comparator $-$ \Ours{}} on the official test sets
  (mm, mean over three seeds), drawn on the $22$ SMPL-X body joints in a front view (the subject's
  left is on the right). Orange: \Ours{} has the lower error; teal: the higher error; marker size
  grows with $|\Delta|$. Values are printed for the wrists and feet. \textbf{(a)}~Controlled S3
  comparison. \textbf{(b)}~S1 and S2, where the comparison with the Stage-1 front end also includes
  $16$k additional training steps.}
  \label{fig:joints}
\end{figure*}
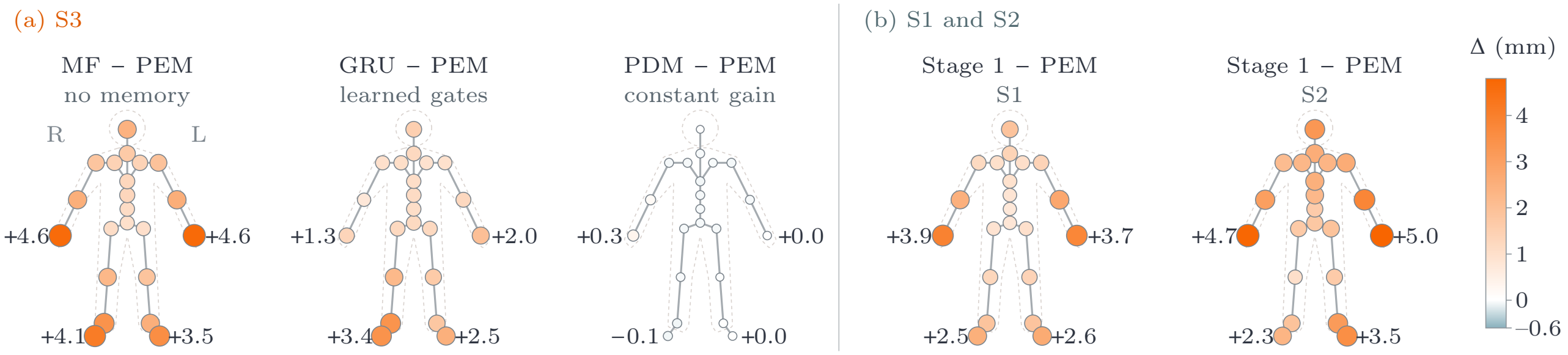

The gain of the memory grows along the kinematic chain and is largest at the wrists and feet
(\cref{fig:joints}). Against \MF{} the World error falls by $1.0$\,mm at the pelvis, by $3.5$--$4.1$\,mm
at the feet and by $4.6$\,mm at both wrists, at the ends of the kinematic chain. The GRU
comparison has the same shape at a smaller scale ($0.7$--$3.4$\,mm), while \Base{} and \Ours{} differ by
at most $0.31$\,mm at any joint. On S1 and S2 the comparison with the Stage-1 front end, which also
includes additional training, shows the same concentration at the extremities ($3.7$--$5.0$\,mm at the
wrists).

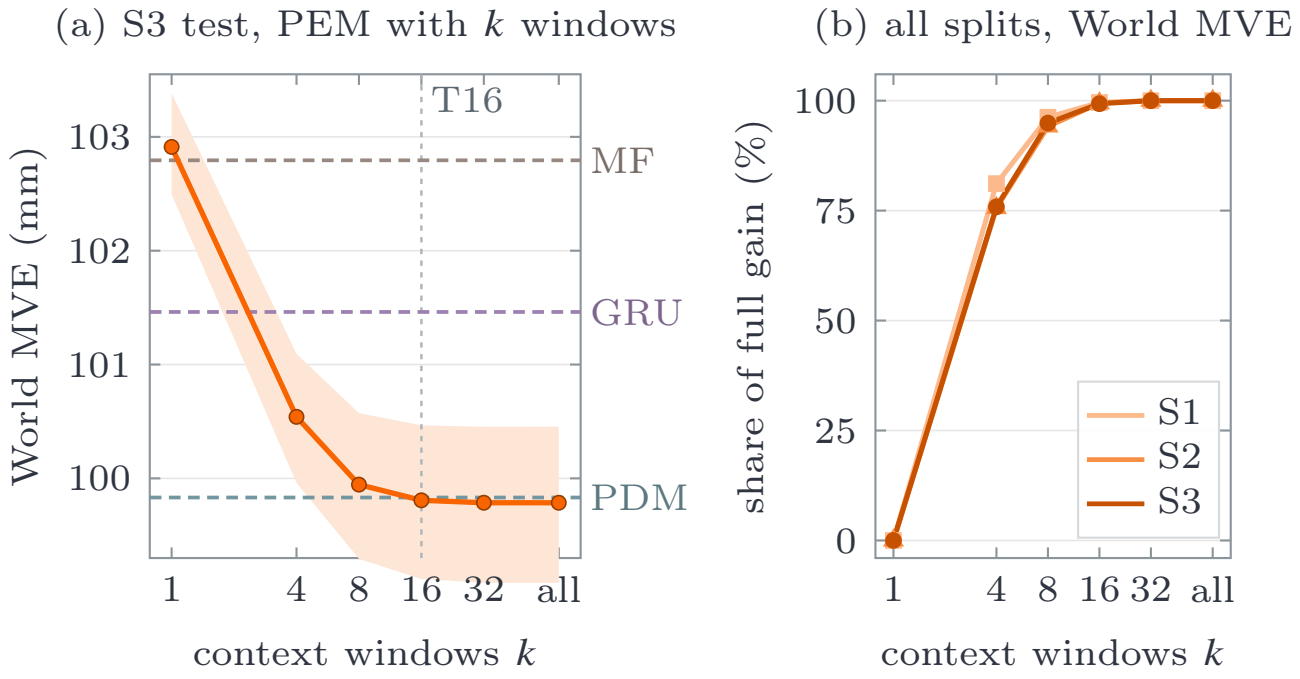
\begin{figure}[t]
  \centering
  \input{figures/fig_context}
  \caption{Context length at test time. \Ours{} is run causally with only the last $k$ windows
  ($k=1$: no temporal context; all: unbounded stream within a recording), with unchanged weights.
  \textbf{(a)}~S3 World MVE, mean over seeds (band: range over seeds); dashed lines show the other arms
  under their evaluation protocol. \textbf{(b)}~Share of the improvement from $k=1$ to the unbounded
  stream that $k$ windows recover, for the three splits.}
  \label{fig:context}
\end{figure}

The memory that carries this gain is short (\cref{fig:context}). To measure its length, we restrict the
context of \Ours{} to the last $k$ windows at test time, without retraining. With $k=1$ all temporal
context is removed ($\gamma=0$, so the write-back vanishes), and \Ours{} is within $0.12$\,mm of \MF{}
on S3 ($102.91$ vs.\ $102.79$\,mm): its per-window path is no better than the memory-free model, and its
whole improvement comes from context. Four windows recover $76$--$81\%$ of the full-context improvement
across the three splits, eight windows $94$--$96\%$, and the $16$ windows of the protocol
$99.3$--$99.6\%$; the unbounded causal stream improves on T16 by at most $0.02$\,mm. The gain therefore
comes from a handful of recent windows, not from long-range integration.

\subsection{Evidence weighting helps when returns are missing}
\label{sec:evidence}

On clean M4Human data, weighting each window by its evidence matches the constant
gain of \Base{}. On S3 the World MVE of the two differs by $0.02$\,mm, with an interval that contains
zero ($-0.02$ to $0.07$) and per-seed differences of both signs (\cref{tab:s3}). Local MVE,
PA-MVE, PA-MJE and Distal MVE favour \Ours{} by $0.05$--$0.21$\,mm (MRE by $0.007^\circ$), TE and the
root orientation favour \Base{} by $0.03$\,mm and $0.02^\circ$, and no difference exceeds $0.25$\,mm. On clean data the
gain of \Ours{} therefore comes from per-part accumulation, which it shares with \Base{}. A secondary
two-seed comparison on S2 agrees (\Base{} lower by
$0.07$\,mm World MVE, CI $-0.11$ to $-0.02$; below $0.15$\,mm on every metric).

The advantage of evidence weighting appears in unmodified data, in the windows where a limb loses its
returns. We counted the radar returns within $10$\,cm of each ground-truth wrist and ankle on the S3
validation set and grouped the part windows by how many of their four input frames contain such a return
(\cref{app:returns}). In windows with returns in one to three of the four frames, \Ours{} lowers the local
error of the part by $0.95$\,mm relative to \Base{} ($95\%$ CI $0.26$--$1.65$; $0.82$--$1.12$\,mm per
seed) and by $6.09$\,mm relative to \MF{} ($4.47$--$7.71$). These windows make up $15\%$ of all part
windows, so the advantage over \Base{} is diluted in averages over the whole body, where the two models
match.

On mmBody, whose test set includes a scene with a covered radar, \Ours{} is more accurate than \Base{}
by $0.46$\,mm MPVE ($0.16$--$0.87$) and $0.32$\,mm MPJPE ($0.04$--$0.70$) (\cref{tab:mmbody-abl}). The
difference is $0.10$--$0.26$\,mm in six scenes and $2.23$\,mm under occlusion, the scene in which the
radar returns are lost (seed values $5.83$, $2.39$ and $-1.54$\,mm). The stress test below removes returns on purpose to
measure this benefit directly.

\begin{table}[t]
  \centering
  \caption{Stress test on the S3 validation set. Rise in error of \Base{} minus that of
  \Ours{}, or of \Ours{} with an altered evidence input, in mm; positive values favour \Ours{}. Mean over
  three seeds with $95\%$ intervals from $2{,}000$ paired draws over $60$ recordings. Seeds: seeds with a
  positive difference. Holm: adjusted $p$ over the four secondary comparisons. Unless noted, the error is
  that of the Distal vertices of the masked limb, translation removed.}
  \label{tab:stress}
  \footnotesize
  \setlength{\tabcolsep}{3pt}
  \begin{tabular}{@{}l c c c c@{}}
    \toprule
    Setting & $\Delta$ & $95\%$ CI & Seeds & Holm \\
    \midrule
    \input{tables/stress_rows.tex} 
    \bottomrule
  \end{tabular}
\end{table}

To test this directly, we removed radar returns on purpose and measured how much the error of each
model rose. The test uses the twelve selected S3 checkpoints of \cref{tab:s3} on the S3 validation set;
no test set was read. Perturbations act on the raw radar volumes before cropping and start every $40$
frames within each continuous segment ($947$ events). The main one masks a limb: for $L$ consecutive
frames, all voxels within $15$\,cm of the ground-truth vertices of the left or right ankle and foot, or
of the left or right wrist, in turn, are set to zero. Two others zero an azimuth sector of $24.75^\circ$
beside the person, set from the input alone to remove half of the person's returns in the median event,
or drop $k$ whole frames. For each model and window we subtract the error on the clean stream from that
on the perturbed stream; for limb masking the error is the mean distance over the Distal vertices of the
masked limb after removing each mesh's translation. Differences \Base{} minus \Ours{} are averaged over
seeds, with $95\%$ intervals from $2{,}000$ paired bootstrap draws over the $60$ validation recordings.
The primary comparison (eight-frame limb masking) and four secondary comparisons with Holm correction
were fixed before the run (\cref{tab:stress}).

With eight frames of limb masking, the error of the masked limb rises by $0.90$\,mm less with \Ours{}
than with \Base{} ($95\%$ CI $0.66$--$1.15$), and the difference is positive for each seed ($0.96$,
$0.67$ and $1.05$\,mm). The mean rise is $19.5$\,mm for \Ours{}, $20.4$\,mm for \Base{}, $21.8$\,mm for
the GRU and $21.9$\,mm for \MF{}. The effect is confined to the masked limb: over the whole body the
difference in World MVE is $0.05$\,mm.

For masks of $1$, $2$, $4$, $8$, $12$ and $16$
frames the advantage is $0.76$, $0.83$, $0.93$, $0.90$, $0.56$ and $0.22$\,mm, largest at four to eight frames; after Holm correction the
four-frame difference is significant ($p=0.002$) and the sixteen-frame difference is not ($p=0.051$). The
other two perturbations also favour \Ours{}, with larger disagreement between seeds: the sector mask
lowers the rise in World MVE by $0.37$\,mm ($0.15$--$0.59$; $0.01$, $0.14$ and $0.97$\,mm per seed), and
after a four-frame drop the rise in Distal MVE over the next $16$ windows is $0.97$\,mm smaller
($0.31$--$1.70$), with one seed favouring \Base{} ($2.36$, $-0.81$ and $1.36$\,mm).

The evidence weights keep the masked windows out of the state, as in the synthetic example of
\cref{fig:attr}. While a limb is masked, the masked windows make up $40\%$ of the state of the masked
parts with \Ours{} and $66\%$ with \Base{}; over the first eight windows after the gap they still make up
$18\%$ and $31\%$. During the gap \Ours{} gives the current window a weight of $0.13$, against $0.25$ for
\Base{}, and after the gap $0.27$ against $0.25$, so it returns to fresh observations once the limb is
seen again.

The advantage depends on the evidence itself, not only on the gate network. We changed only the evidence
entering the memory of \Ours{}, each time with a clean reference under the same change, and repeated the
eight-frame limb mask (\cref{tab:stress}, lower part). Shuffling the evidence in time or across parts, or
replacing it by the training mean of each part, reduces the advantage over \Base{} to $0.16$, $-0.12$ and
$0.15$\,mm, and fixing the gates at their training means to $0.03$\,mm. Each change removes more than half
of the advantage, the criterion fixed before the run.

\subsection{Efficiency}
\label{sec:efficiency}

\begin{table}[t]
  \centering
  \caption{Per-frame cost on one RTX~4080 (batch $1$, BF16).}
  \label{tab:eff}
  \footnotesize
  \setlength{\tabcolsep}{3pt}
  \begin{tabular}{@{}l c c c r@{}}
    \toprule
    Model & L1 (ms) & Mem.\ (ms) & FPS & State (B) \\
    \midrule
    No memory                    & 4.87 / 6.32 & 0.02 & 119--121 & 0 \\
    GRU, stream                  & 5.18 / 6.87 & 0.24 & 114--116 & 2,816 \\
    \Ours{}, stream              & 5.47 / 6.65 & 0.55 & 112 & 4,576 \\
    \Ours{}, recompute 16 & 11.24 / 13.15 & 6.20 & 68--69 & 275,968 \\
    \bottomrule
  \end{tabular}
\end{table}

\begin{figure}[t]
  \centering
  \input{figures/fig_eff}
  \caption{Where the time goes: median GPU time per frame by stage (RTX~4080, batch~$1$) and the state each stream carries. Stages are timed separately with
  synchronisation, so the bars are longer than the end-to-end latency of \cref{tab:eff}. The memory
  is a small slice of the frame in streaming form; recomputing the last $16$ windows instead makes it
  the largest stage.}
  \label{fig:eff}
\end{figure}
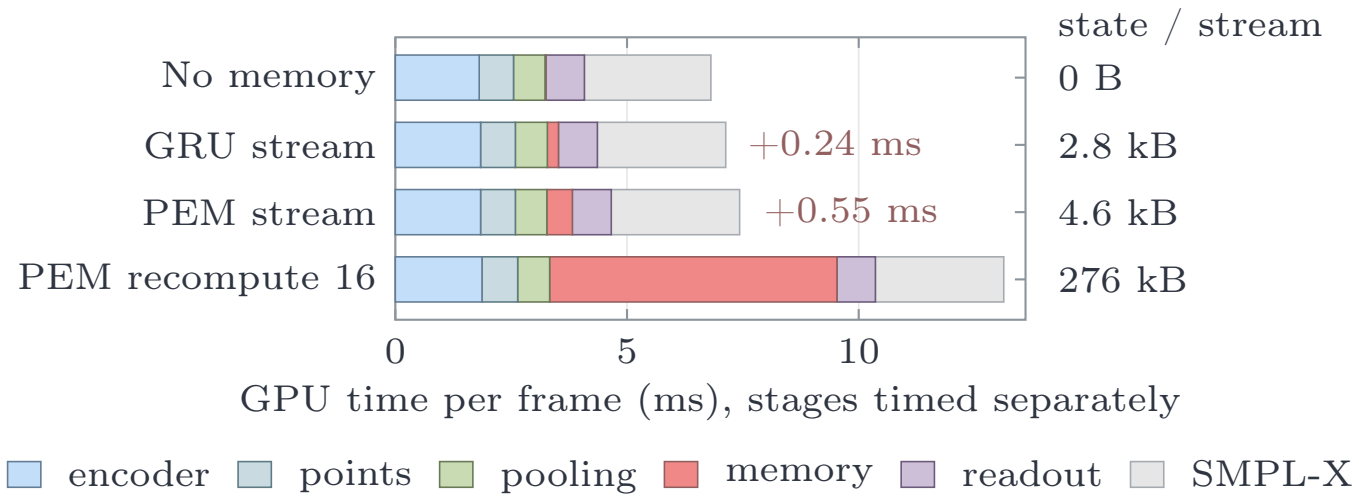

\Cref{tab:eff} was measured on one RTX~4080 at batch size $1$ in BF16 over two runs of $1{,}500$ frames. L1 is the
latency from collated input to SMPL-X parameters (median / p99), FPS is the end-to-end rate including data loading and the
SMPL-X layer, and State is the number of bytes carried per stream.
In the streaming form used at deployment, the memory adds $0.60$\,ms to the median latency of the front
end, and the model runs at about $112$ frames per second end to end (\cref{tab:eff,fig:eff}). No frame
exceeded the $83$\,ms interval of a $12$\,Hz radar in any configuration. Recomputing the last $16$ windows at every step, as
the T16 protocol is defined, would cost $6.2$\,ms per frame; the $O(1)$ recursion avoids this and
produces the same outputs as the offline causal computation (\cref{app:streaming}), i.e.\ the unbounded
causal stream, which differs from T16 by at most $0.02$\,mm World MVE on the official test sets
(\cref{fig:context}). The deployed form is therefore as accurate as the evaluated one. The GRU step is
faster ($0.24$ vs.\ $0.55$\,ms), but the end-to-end difference is below $0.3$\,ms, which does not matter
at these frame rates.

\begin{table}[t]
  \centering
  \caption{End-to-end \Ours{} inference on an Intel N150 mini PC (FP32).}
  \label{tab:n150}
  \footnotesize
  \setlength{\tabcolsep}{3pt}
  \begin{tabular}{@{}l r r r r r r@{}}
    \toprule
    Input & Mesh/s & P50 (ms) & P99 (ms) & Mem.\ (ms) & Power (W) & J/mesh \\
    \midrule
    Unpaced & 22.73 & 87.52 & 101.59 & 0.50 & 15.34 & 0.677 \\
    20\,Hz  & 19.95 & 78.07 &  92.66 & 0.46 & 15.27 & 0.763 \\
    10\,Hz  & 10.01 & 77.43 &  94.29 & 0.42 &  8.31 & 0.832 \\
    \bottomrule
  \end{tabular}
\end{table}

We also ran the model on an Intel N150 mini PC without a discrete GPU, in FP32 at batch size $1$ and without
retraining or quantisation. Each run replays the same $1{,}500$ validation frames as five $300$-frame segments, with the
memory reset at the start of each segment and $50$ warm-up frames. Timing includes pipeline fill and drain and
excludes compilation, sensor acquisition and disk I/O; latency runs from frame assembly when frames are unpaced and
from the scheduled arrival, queueing included, when they are paced. Power is processor package power including the
integrated GPU, and energy is integrated from RAPL without subtracting idle consumption. OpenVINO executes the first two encoder
stages on the integrated GPU, and the CPU executes the remaining stages, the point readout, the memory and the
SMPL-X layer. Without pacing, the pipeline produces $22.7$ complete meshes per second at $15.3$\,W of processor package
power, almost twice the $12$\,Hz frame rate of the radar (\cref{tab:n150}). When frames arrive on a fixed schedule
at $10$ or $20$\,Hz, a range that contains the radar rate, the median latency from arrival to mesh stays near
$78$\,ms, within one radar frame interval, and the $99$th percentile stays below $95$\,ms. The memory update accounts
for $0.42$--$0.50$\,ms of this latency, less than $0.6\%$ of the median, so the per-window front end alone sets
the speed of the deployed system. Deployment leaves the estimates unchanged: on the replayed frames, every error
metric we report differs from the desktop reference by less than $0.001$\,mm.

%% file: tables/main_rows.tex
    Stage-1 front end (ours)        & RT  & 56.0 & 48.7 & 9.2 & 34.9 && 106.5 & 96.6 & 13.9 & 72.6 && --- & --- & --- & --- \\
    \MF{}, no memory (ours)        & RT  & --- & --- & --- & --- && --- & --- & --- & --- && 102.8 & 88.0 & 14.7 & 59.0 \\
    \Ours{} (ours)                  & RT  & \textbf{53.6} & \textbf{47.0} & \textbf{8.9} & 33.8 && \textbf{103.2} & \textbf{94.0} & \textbf{13.6} & \textbf{70.3} && \textbf{99.8} & \textbf{85.7} & \textbf{14.4} & \textbf{57.6} \\

%% file: figures/fig_sota.tex
\gdef\mbPV{88.4}\gdef\mbPJ{67.2}%
\includegraphics{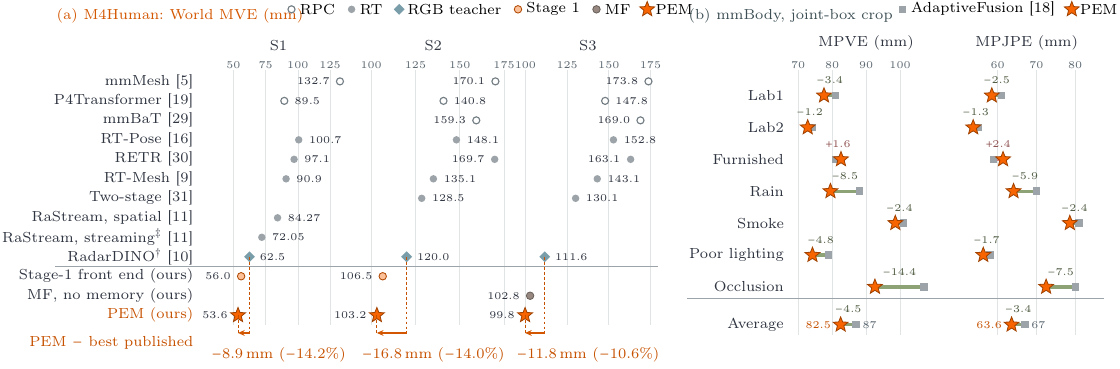}

%% file: tables/mmbody_rows.tex
    \multirow{2}{*}{mmBody$^{\ast}$~\cite{mmbody}} & \multirow{2}{*}{GT skel.} & MPJPE & 78 & 58 & 82 & 88 & 87 & 75 & 107 && 82 \\
     &  & MPVE & 95 & 66 & 104 & 102 & 100 & 95 & 141 && 100 \\
    \addlinespace[2pt]
    mmDiff$^{\dagger}$~\cite{mmdiff} & pelvis & MPJPE & 59.5 & 69.4 & 67.2 & 71.0 & 76.9 & 65.1 & 67.5 && 68.1 \\
    \Ours{} (ours) & pelvis & MPJPE & 60.4 & 57.5 & 67.5 & 68.0 & 78.2 & 63.3 & 76.0 && 67.2 \\
     &  & MPVE & 82.1 & 79.1 & 91.0 & 84.4 & 98.4 & 83.5 & 101.0 && 88.4 \\
    \addlinespace[2pt]
    \multirow{2}{*}{AdaptiveFusion~\cite{adaptivefusion}} & \multirow{2}{*}{joint box} & MPJPE & 61 & 55 & \textbf{59} & 70 & 81 & 58 & 80 && 67 \\
     &  & MPVE & 81 & 74 & \textbf{81} & 88 & 101 & 79 & 107 && 87 \\
    \multirow{2}{*}{\Ours{} (ours)} & \multirow{2}{*}{joint box} & MPJPE & \textbf{58.5} & \textbf{53.7} & 61.4 & \textbf{64.1} & \textbf{78.6} & \textbf{56.3} & \textbf{72.5} && \textbf{63.6} \\
     &  & MPVE & \textbf{77.6} & \textbf{72.8} & 82.6 & \textbf{79.5} & \textbf{98.6} & \textbf{74.2} & \textbf{92.6} && \textbf{82.5} \\

%% file: figures/fig_qual.tex
\begingroup
\definecolor{gtBlue}{HTML}{1A50A0}%
\definecolor{trailBlue}{HTML}{1F5FD0}%
\newcommand{\qkey}[1]{\tikz[baseline=-0.65ex]{\filldraw[#1, rounded corners=1pt] (0,-0.085) rectangle (0.32,0.085);}}%
\newcommand{\qlab}[1]{\parbox[t]{0.1\textwidth}{\centering\scriptsize\linespread{0.9}\selectfont #1}}%
\makebox[\textwidth][l]{\scriptsize\textbf{(a)}\hfill
  \qkey{fill=pOrange, draw=pOrange, line width=0.6pt}~\Ours{} (prediction)\qquad
  \qkey{fill=gtBlue!40, draw=gtBlue, line width=0.6pt}~ground truth\qquad
  \tikz[baseline=-0.65ex]{\shade[left color=trailBlue!45, right color=trailBlue!5, rounded corners=1pt] (0,-0.085) rectangle (0.55,0.085);}~ground-truth motion (b)}\\[1pt]
\includegraphics[width=\textwidth]{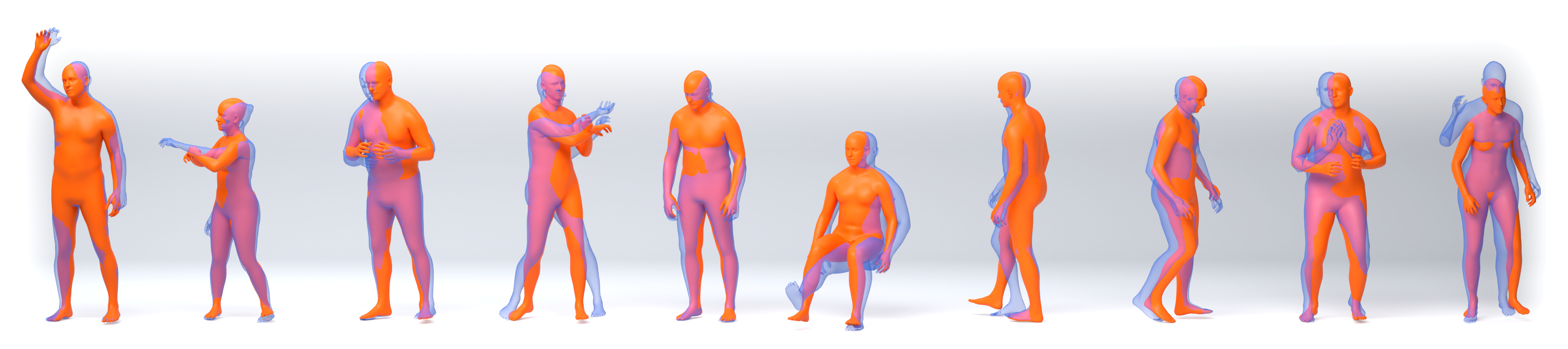}\\[1pt]
\qlab{Chest expanding vertically}\qlab{Throwing toward right side}\qlab{Left side lunge}\qlab{Tai Chi}%
\qlab{High knees}\qlab{Sit and right leg kick}\qlab{Walk in curves (fast)}\qlab{Badminton}%
\qlab{Free-place boxing}\qlab{Basketball}\\[3pt]
\makebox[\textwidth][l]{\scriptsize\textbf{(b)}}\\[-1pt]
\makebox[\textwidth][c]{\includegraphics{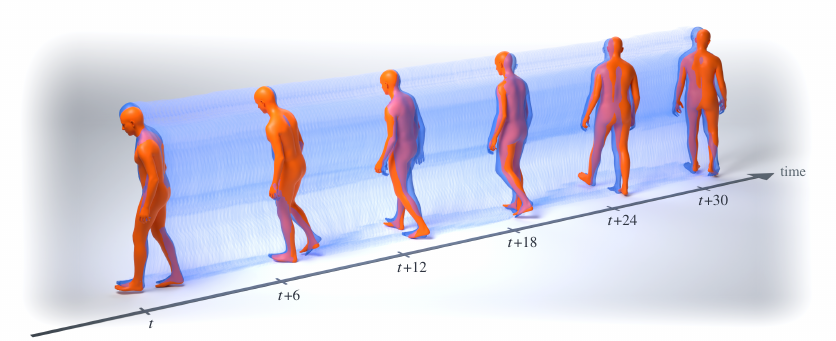}}
\endgroup

%% file: tables/s3_rows.tex
    Added params & 0 & 44{,}592 & 18{,}886 & 19{,}011 \\
    World MVE (mm) & 102.79 & 101.46 & 99.83 & \textbf{99.81} \\
     & {\scriptsize\color{black!60}$\pm$0.68} & {\scriptsize\color{black!60}$\pm$1.50} & {\scriptsize\color{black!60}$\pm$0.65} & {\scriptsize\color{black!60}$\pm$0.68} \\
    \midrule
    \multicolumn{5}{@{}l}{\emph{Comparator $-$ \Ours{} [$95\%$ CI]; $>0$ favours \Ours{}}} \\
    World MVE (mm) & $+2.99$ & $+1.65$ & $+0.02$ & --- \\
     & {\scriptsize\color{black!60}[2.75, 3.24]} & {\scriptsize\color{black!60}[1.42, 1.90]} & {\scriptsize\color{black!60}[$-$0.02, 0.07]} & \\[1pt]
    Local MVE (mm) & $+3.37$ & $+1.81$ & $+0.06$ & --- \\
     & {\scriptsize\color{black!60}[3.09, 3.65]} & {\scriptsize\color{black!60}[1.51, 2.11]} & {\scriptsize\color{black!60}[0.02, 0.10]} & \\[1pt]
    Distal MVE (mm) & $+5.46$ & $+2.58$ & $+0.21$ & --- \\
     & {\scriptsize\color{black!60}[4.82, 6.12]} & {\scriptsize\color{black!60}[2.00, 3.24]} & {\scriptsize\color{black!60}[0.07, 0.34]} & \\[1pt]
    MRE ($^\circ$) & $+0.282$ & $+0.195$ & $+0.007$ & --- \\
     & {\scriptsize\color{black!60}[0.259, 0.306]} & {\scriptsize\color{black!60}[0.170, 0.221]} & {\scriptsize\color{black!60}[0.002, 0.011]} & \\[1pt]
    Seeds, \Ours{} lower & 3/3 & 3/3 & 2/3 & --- \\
    \midrule
    World MVE & \Ours{} lower & \Ours{} lower & no difference & --- \\

%% file: figures/fig_s3res.tex
\includegraphics{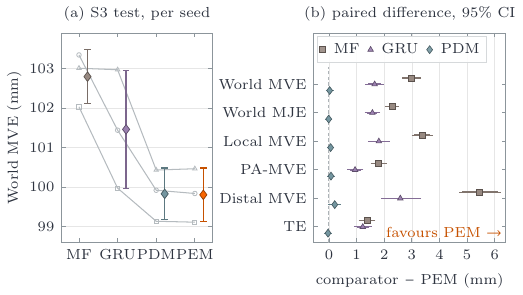}

%% file: tables/static_rows.tex
\MF{} & 0 & 87.07 $\pm$ 0.33 & 86.84 & 2.53 [2.21, 2.88]\\
Static-47 & 18,867 & 87.04 $\pm$ 0.25 & 86.76 & 2.50 [2.19, 2.83]\\
Static-487 & 190,027 & 87.04 $\pm$ 0.30 & 86.80 & 2.50 [2.18, 2.85]\\
GRU & 44,592 & 85.23 $\pm$ 0.20 & 85.13 & 0.68 [0.53, 0.83]\\
\Base{} & 18,886 & 84.68 $\pm$ 0.26 & 84.61 & 0.14 [0.06, 0.23]\\
\textbf{\Ours{}} & 19,011 & 84.54 $\pm$ 0.32 & 84.49 & ---\\

%% file: tables/full_rows.tex
     & Stage 1 & 56.01 & 48.73 & 9.23 & 34.92 & 51.15 & 35.15 & 30.67 & 89.65 \\
    \multirow{-2}{*}{S1} & \Ours{} & 53.56 & 46.98 & 8.91 & 33.84 & 48.21 & 33.46 & 29.41 & 84.96 \\
    \midrule
     & Stage 1 & 106.54 & 96.58 & 13.86 & 72.59 & 90.45 & 56.61 & 48.84 & 154.69 \\
    \multirow{-2}{*}{S2} & \Ours{} & 103.20 & 93.97 & 13.59 & 70.33 & 87.54 & 54.95 & 47.45 & 148.92 \\
    \midrule
     & \MF{} & 102.79 & 87.95 & 14.71 & 59.00 & 93.63 & 70.17 & 59.49 & 198.99 \\
     & GRU & 101.46 & 87.24 & 14.62 & 58.84 & 92.06 & 69.32 & 59.01 & 196.11 \\
     & \Base{} & 99.83 & 85.66 & 14.43 & 57.58 & 90.32 & 68.45 & 58.16 & 193.73 \\
    \multirow{-4}{*}{S3} & \Ours{} & 99.81 & 85.67 & 14.43 & 57.62 & 90.26 & 68.38 & 58.12 & 193.53 \\

%% file: tables/mmbody_abl_rows.tex
    Stage-1 front end  & 69.46\,$\pm$\,0.93 & 91.72\,$\pm$\,0.36 & --- \\
    \midrule
    \MF{}              & 67.87\,$\pm$\,0.33 & 89.50\,$\pm$\,0.12 & $+1.10$\,{\scriptsize[0.85, 1.39]} \\
    GRU                & 68.02\,$\pm$\,0.08 & 89.69\,$\pm$\,0.40 & $+1.29$\,{\scriptsize[0.89, 1.91]} \\
    \Base{}            & 67.54\,$\pm$\,0.40 & 88.86\,$\pm$\,0.17 & $+0.46$\,{\scriptsize[0.16, 0.87]} \\
    \Ours{}            & 67.23\,$\pm$\,0.48 & 88.40\,$\pm$\,0.42 & --- \\

%% file: figures/fig_joints.tex
\includegraphics{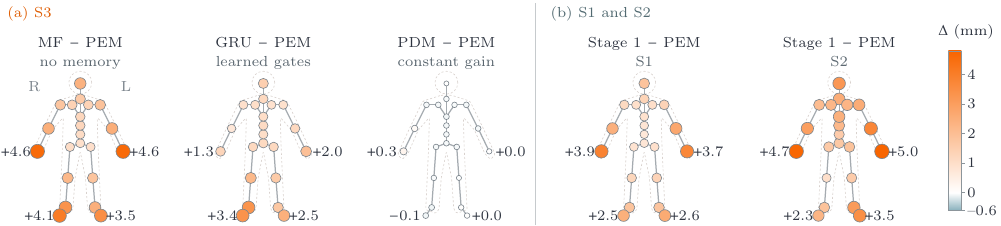}

%% file: figures/fig_context.tex
\includegraphics{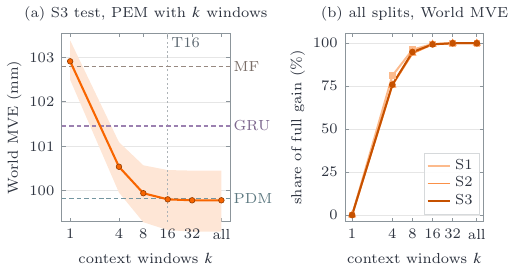}

%% file: tables/stress_rows.tex
\multicolumn{5}{@{}l}{\emph{Perturbation} (error of the masked limb unless noted)}\\
\quad Limb, $8$ frames (primary) & 0.90 & [0.66, 1.15] & 3/3 & ---\\
\quad Limb, $4$ frames & 0.93 & [0.69, 1.20] & 3/3 & 0.002\\
\quad Limb, $16$ frames & 0.22 & [0.00, 0.44] & 3/3 & 0.051\\
\quad Sector, $8$ frames (World) & 0.37 & [0.15, 0.59] & 3/3 & 0.002\\
\quad Frame drop, $4$ frames (Distal, after) & 0.97 & [0.31, 1.70] & 2/3 & 0.014\\
\midrule
\multicolumn{5}{@{}l}{\emph{Evidence input of \Ours{}} (limb, $8$ frames)}\\
\quad As computed & 0.90 & [0.66, 1.15] & 3/3 & ---\\
\quad Shuffled in time & 0.16 & [$-$0.00, 0.32] & 2/3 & ---\\
\quad Shuffled across parts & $-$0.12 & [$-$0.30, 0.06] & 2/3 & ---\\
\quad Training mean per part & 0.15 & [0.01, 0.30] & 2/3 & ---\\
\quad Gates fixed at training mean & 0.03 & [$-$0.11, 0.18] & 2/3 & ---\\

%% file: figures/fig_eff.tex
\includegraphics{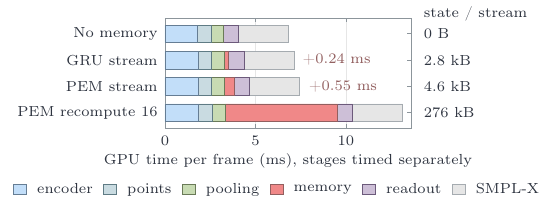}

%% file: sections/06_discussion.tex
\section{Discussion}
\label{sec:discussion}

The weights $\alpha_{t,s}$ give an exact account of what the memory holds: given the gates that were
realised, $h_t=\sum_s\alpha_{t,s}q_s$. They describe the part state; the write-back, the skeletal
attention and the SMPL-X layer are nonlinear, so we use $\alpha$ to inspect the memory and not to
attribute the final mesh. The evidence weight grows with a part's share of the returns, a learned signal
shaped by specular reflection, multipath and the soft part assignment rather than a visibility measure,
and the state combines only observations that were actually made.

Evidence weighting pays off when the returns of a part are lost. Such windows are a minority, about
$15\%$ of the wrist and ankle windows of the S3 validation set, so the evidence weights match the
constant gain in whole-body averages and gain within these windows (\cref{sec:evidence}). When the returns of a limb
are removed, \Base{} keeps writing the empty windows into its state, whereas the evidence weights hold the
earlier state, and the error of the limb rises less (\cref{sec:evidence}). The protection is strongest
for gaps of a few frames and narrows as the retention discounts the stored mass, in line with the
smaller advantage at $16$ frames. Fading is also necessary: when a wrist or ankle has no returns in the
current four frames, $99.8\%$ of such windows have a return within the preceding twelve frames, but only
$41\%$ have one while the joint was within $10$\,cm of its current position (\cref{app:returns}). Earlier
observations of a limb are almost always available but often outdated, so the memory discounts them at
every step instead of holding them indefinitely.

In all compared models the translation is anchored to the occupancy-weighted centroid of the current
window and the memory acts on part tokens, so the comparisons concern body articulation and shape, with
global localisation handled identically in every arm.

A per-person state of a few kilobytes and an $O(1)$ update make the memory easy to run next to the
sensor: on a $15$\,W mini PC the full model produces meshes at almost twice the radar frame rate
(\cref{tab:n150}), and resetting the memory at every gap keeps its behaviour predictable when frames are
lost. Radar does not capture appearance, but body shape and motion can still be identifying; deployments
should treat mesh streams as personal data.

\section{Conclusion}
\label{sec:conclusion}

We introduced a part-evidence memory for radar human mesh recovery: a per-part temporal accumulator
whose update is the information form of a fading-memory filter and whose state is, at every step, a
convex combination of past observations with closed-form weights. It adds $0.43\%$ parameters, costs
about half a millisecond per frame and carries a few kilobytes of state per person.

Under a locked protocol on M4Human, per-part accumulation lowered the cross-action World vertex error
by $3.0$\,mm relative to a memory-free model with the same training budget and by $1.7$\,mm relative to a
GRU, mostly at the wrists and feet, and on mmBody it lowered the vertex error in every test scene; Residual blocks without memory, one
as large as ours and one ten times larger, did not reproduce this gain on the validation set, so it comes
from the context of earlier windows and not from the added parameters. Evidence weighting matched the constant gain in whole-body averages and mattered when
returns were missing: in unmodified windows where a wrist or ankle lost some of its returns it lowered
the error of that part by a further $0.95$\,mm, and in the stress test it kept masked windows out of the state and reduced the
rise in the error of a masked limb, and most of this advantage disappeared when the evidence was
shuffled. On both benchmarks the model reached lower vertex errors than the published radar-only results in our comparison.

With constant gains the update reduces to the \basename{}, whose weights fall geometrically with age; in
general its weights are a softmax over log-evidence and accumulated log-retention. We hope that this
combination of a learned front end with a transparent state helps radar sensing systems that must be
both accurate and inspectable.

%% file: sections/A_derivations.tex
\section{Derivation of the Update}
\label{app:derivations}

This appendix derives the update of \cref{sec:memory} step by step and states what each of its pieces is
for. We keep the mathematics to what is needed to follow the reasoning. Every identity below was also
checked numerically against a direct implementation of \cref{eq:gamma,eq:update,eq:mass} on random gate
sequences, to machine precision (errors below $10^{-14}$). Throughout, one body part is considered and
its index is dropped, and time is counted from the last reset, so $s=0$ is the first window after a
reset.

\subsection{Step 1: The evidence of one window}
\label{app:geometry}

\begin{figure}[t]
  \centering
  \input{figures/fig_app_evidence}
  \caption{Geometry of the part evidence (2-D projection, five part groups). \textbf{(a)}~Query points
  coloured by their dominant part, part centres $c_j$ drawn from the body centre $\bar p$ (disc area
  $\propto r_j$), and the shares $r_j$. \textbf{(b)}~The share-weighted vectors $r_jc_j$ placed head to
  tail close into a polygon (\cref{eq:barycentre}): $\bar p$ is the share-weighted barycentre of the
  part centres and is pulled towards parts that return more energy. Values are illustrative and satisfy
  the identity exactly.}
  \label{fig:app-evidence}
\end{figure}
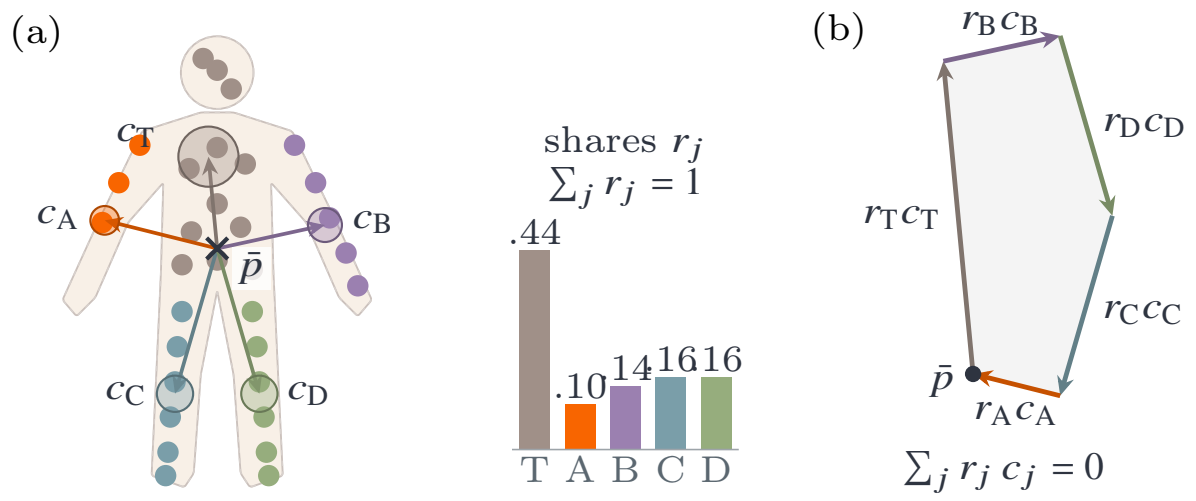

The front end already assigns every query point $i$ softly to the parts, with weight $m_{ij}=w_ia_{ij}$
(\cref{eq:evidence}). Two numbers per part summarise this assignment without any learned parameter.
The share $r_j=\sum_im_{ij}/\sum_iw_i$ says \emph{how much} of the window's returns the part receives;
the shares are non-negative and sum to one. The centre $c_j$ says \emph{where} those returns lie: it is
the weighted mean of the part's returns, measured from the body centre $\bar p$. Because $\bar p$ is
itself the occupancy-weighted mean of all returns, the part centres balance around it: since
$\sum_ja_{ij}=1$, \cref{eq:evidence} gives
\begin{equation}
  \begin{aligned}
  \textstyle\sum_j r_j\,c_j
  &=\frac{\sum_i\big(\sum_j a_{ij}\big)\,w_i\,(x_i-\bar p)}{\sum_i w_i}\\
  &=\frac{\sum_i w_ix_i}{\sum_i w_i}-\bar p=0,
  \end{aligned}
  \label{eq:barycentre}
\end{equation}
so $\bar p$ is pulled towards the parts that return more energy (\cref{fig:app-evidence}). Both
quantities are weighted sums over the query points of the window, so they add no learned parameter and
little computation. The pair $(c_j,r_j)$ does not change when the person walks, since both are measured
relative to $\bar p$; it does change when the part moves relative to the body or when its returns
disappear. That is the information a memory needs in order to decide how much to trust the current
window, and it is why the gate reads $c_t$, $r_t$ and the distance $d_t=\lVert c_t-\pi_{t-1}\rVert$
rather than absolute positions. It also shows why global translation is read out against a shared anchor: the
readout $\tau=\bar p+0.5\tanh(\cdot)$ is anchored to a point that moves when parts gain or lose returns
(\cref{sec:discussion}).

\subsection{Step 2: Averaging the windows that observed the part}
\label{app:average}

Suppose each window $s$ provides an observation $q_s$ of the part and a confidence $\omega_s\ge0$.
Without any model of motion, the natural estimate is the confidence-weighted mean
$h_t=\sum_s\omega_sq_s/\sum_s\omega_s$. It can be computed as a stream that keeps only the running total
$\mu_t=\mu_{t-1}+\omega_t$. The numerator of the mean over windows $0,\dots,t-1$ equals
$\mu_{t-1}h_{t-1}$, so adding window $t$ gives
\begin{equation}
  \begin{aligned}
  h_t&=\frac{\mu_{t-1}h_{t-1}+\omega_tq_t}{\mu_{t-1}+\omega_t}=q_t+\gamma_t\,(h_{t-1}-q_t),\\
  \gamma_t&=\frac{\mu_{t-1}}{\mu_{t-1}+\omega_t}.
  \end{aligned}
  \label{eq:runningmean}
\end{equation}
This is the origin of the evidence mass $\mu$ and of the mixing coefficient $\gamma$: the state moves
towards the new observation in proportion to how much evidence the window brings compared with
everything seen so far. Two cases are worth noting. A window without returns ($\omega_t=0$) gives
$\gamma_t=1$ and leaves the state untouched, instead of overwriting it with an uninformative token. And
an empty memory ($\mu_{t-1}=0$) gives $\gamma_t=0$, so the first window after a reset is taken as it is.

\subsection{Step 3: Forgetting old windows}
\label{app:filter}

A plain average never forgets, but a body moves. We therefore shrink the accumulated mass by a
retention $\lambda_t\in(0.5,0.99)$ before adding the new window, $\tilde\mu_t=\lambda_t\mu_{t-1}$, and
use $\tilde\mu_t$ in place of $\mu_{t-1}$ in \cref{eq:runningmean}. This is \cref{eq:gamma,eq:update}.
Old windows now count less, and how much less is set per window by $\lambda_t$.

The same update appears in estimation theory as the fading-memory form of the Kalman
filter~\cite{jazwinski1970}. Read $\mu$ as accumulated information and $\omega_t$ as the information of
the current observation, and let the latent quantity follow a random walk whose noise inflates the
predicted variance by the factor $1/\lambda_t$. In information form, the prediction and update steps
are
\begin{equation*}
  \begin{aligned}
  \tilde\mu_t&=\lambda_t\mu_{t-1},\qquad K_t=\frac{\omega_t}{\tilde\mu_t+\omega_t},\\
  h_t&=h_{t-1}+K_t\,(q_t-h_{t-1}),
  \end{aligned}
\end{equation*}
and the information after the update is $\tilde\mu_t+\omega_t$, before the cap of Step~4. Since
$K_t=1-\gamma_t$, the posterior mean is $h_t$ of \cref{eq:update}. We use this correspondence to explain the form of the
update, not to claim optimality: the observation $q_t$ is a learned feature whose errors are neither
Gaussian nor independent over time, $\omega_t$ is learned end to end rather than estimated from an error
variance, and one gain is shared by all $48$ dimensions of the state.

\subsection{Step 4: Capping the evidence mass}
\label{app:cap}

If a part is observed in every window with constant gains and no cap, its mass obeys
$\mu_t=\lambda\mu_{t-1}+\omega$ from $\mu_0=\omega$, so
\begin{equation}
  \mu_t=\omega\sum_{k=0}^{t}\lambda^k=\omega\,\frac{1-\lambda^{t+1}}{1-\lambda}\ \longrightarrow\ \frac{\omega}{1-\lambda},
  \label{eq:massseries}
\end{equation}
which for $\lambda$ close to one is large; the state would then hardly move when the part really
changes. Under constant gains this limit would exceed a cap $\mumax$ exactly when $\lambda>1-\omega/\mumax$,
i.e.\ for $\lambda>7/8$ with $\omega=1$ and $\mumax=8$. We therefore cap the mass at $\mumax=8$
(\cref{eq:mass}). In the filter reading this is a floor on the posterior variance. Its practical effect
is a uniform bound on how much the past can weigh against a window with evidence $\omega_t$: $\gamma_t$
increases with $\tilde\mu_t$, and since $\lambda_t<0.99$,
$\tilde\mu_t=\lambda_t\mu_{t-1}\le\mumax\lambda_t<8\times0.99=7.92$, so
\begin{equation}
  \gamma_t\le\frac{\mumax\lambda_t}{\mumax\lambda_t+\omega_t}<\frac{7.92}{7.92+\omega_t},
  \label{eq:gbound}
\end{equation}
so a part that keeps being observed forgets its past at least geometrically. Conversely, a part that
is not observed keeps its state while its mass decays by $\lambda_t$ per window, so when it reappears the
first new observation receives more weight than it would have received before the gap.

\subsection{Step 5: Composition of the state}
\label{app:convex}

Each step mixes the old state and the new observation with weights $\gamma_t$ and $1-\gamma_t$. Unrolling
these mixtures gives the attribution of \cref{eq:alpha}.

\begin{proposition}[Convex combination]\label{prop:convex}
For any gate values with $\gamma_0=0$ and $\gamma_s\in[0,1]$, the state is $h_t=\sum_{s=0}^t\alpha_{t,s}q_s$
with $\alpha_{t,s}=(1-\gamma_s)\prod_{u=s+1}^{t}\gamma_u\ge0$ and $\sum_s\alpha_{t,s}=1$; the anchor is
$\pi_t=\sum_s\alpha_{t,s}c_s$ with the same weights.
\end{proposition}
\noindent\emph{Proof.} By induction over $t$. For $t=0$, $\gamma_0=0$ gives $h_0=q_0$ and
$\alpha_{0,0}=1$. If $h_{t-1}=\sum_{s<t}\alpha_{t-1,s}q_s$, then $h_t=\gamma_th_{t-1}+(1-\gamma_t)q_t$
gives $\alpha_{t,s}=\gamma_t\alpha_{t-1,s}$ for $s<t$ and $\alpha_{t,t}=1-\gamma_t$: window $s$ enters
with weight $1-\gamma_s$ and is then multiplied by $\gamma_u$ at every later step $u$. The weights sum to
one because the share not yet assigned after step $t$ is $\prod_{u=0}^t\gamma_u$, which is zero since
$\gamma_0=0$. The anchor follows the same recursion with $c_s$ in place of $q_s$.

\begin{figure}[t]
  \centering
  \resizebox{\columnwidth}{!}{\input{figures/fig_app_update}}
  \caption{Geometry of the update (2-D projection; $\gamma=(0,.5,.6,.3,.7)$). \textbf{(a)}~Each step
  places $h_t$ on the segment from $q_t$ to $h_{t-1}$, at distance $\gamma_t\lVert h_{t-1}-q_t\rVert$
  from $q_t$; the state therefore never leaves the convex hull of the observations, and
  $h_4=\sum_s\alpha_{4,s}q_s$ with the weights shown in the inset. \textbf{(b)}~The anchor follows the
  same interpolation towards the current part centre $c_t$; the gate reads the distance $d_t$ between
  $c_t$ and the evidence-weighted mean $\pi_{t-1}$ of past centres.}
  \label{fig:app-update}
\end{figure}
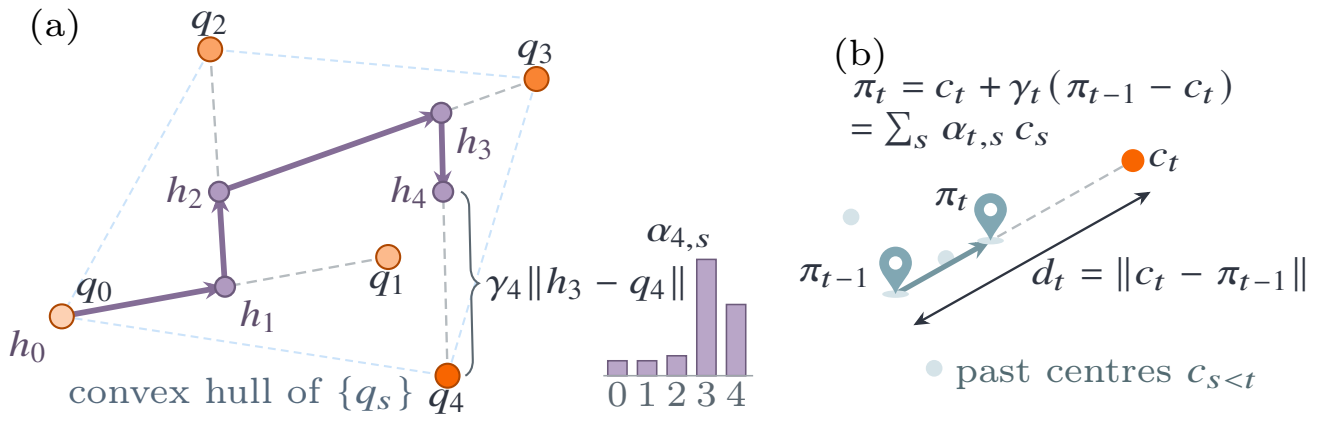

Combining the unrolled mass with the unrolled state gives an equivalent form that makes the role of the
evidence explicit. Write $S_t=\tilde\mu_t+\omega_t$ for the mass before the cap, so that
$\mu_t=\kappa_tS_t$ with $\kappa_t=\min(1,\mumax/S_t)$, and let $\rho_u=\lambda_u\kappa_{u-1}$. Then
$\tilde\mu_u=\lambda_u\mu_{u-1}=\lambda_u\kappa_{u-1}S_{u-1}=\rho_uS_{u-1}$, so that
$1-\gamma_s=\omega_s/S_s$ and $\gamma_u=\tilde\mu_u/S_u=\rho_uS_{u-1}/S_u$, and for $S_t>0$ the product in
\cref{prop:convex} telescopes,
\begin{equation}
  \alpha_{t,s}=\frac{\omega_s}{S_s}\prod_{u=s+1}^{t}\frac{\rho_u\,S_{u-1}}{S_u}
  =\frac{\omega_s}{S_t}\prod_{u=s+1}^{t}\rho_u,
  \label{eq:telescope}
\end{equation}
where unrolling $S_t=\rho_tS_{t-1}+\omega_t$ gives $S_t=\sum_{s'\le t}\omega_{s'}\prod_{u=s'+1}^t\rho_u$.
Hence
\begin{equation}
  \begin{aligned}
  \alpha_{t,s}&=\frac{\omega_s\prod_{u=s+1}^t\rho_u}{\sum_{s'\le t}\omega_{s'}\prod_{u=s'+1}^t\rho_u}\\
  &=\operatorname*{softmax}_{s\le t}\Big(\log\omega_s+\sum_{u=s+1}^{t}\log\rho_u\Big),
  \end{aligned}
  \label{eq:softmax}
\end{equation}
where $\rho_u=\lambda_u$ while the cap is inactive ($\kappa=1$) and is further reduced by the factor
$\mumax/S_{u-1}$ when the cap clips the mass of the previous step. The memory is therefore a causal attention over the
part's own past: the logit of a window is its log-evidence plus the log-retention accumulated since. This
form has three useful consequences. The state is bounded, $h_t\in(-1,1)^{48}$, for every input sequence,
and so is the write-back, $\lVert z'_t-z_t\rVert\le2\sqrt{48}\,\lVert W_p\rVert_2\,\gamma_t$. A window
without returns ($\omega_s=0$) receives no weight at all. And, while the cap is inactive, only the
\emph{relative} evidence of the windows matters: multiplying every $\omega_s$ by the same constant leaves
all weights unchanged. \Cref{fig:app-update} shows the geometry of a single step.

\subsection{Step 6: Constant gains}
\label{app:const}

The softmax form also shows what is left when the gains do not depend on the data.

\begin{proposition}[Constant gains: the \basename{}]\label{prop:const}
If $\omega_t\equiv\omega>0$ and $\lambda_t\equiv\lambda$ and the cap is inactive, then
\begin{equation}
  \alpha_{t,s}=\frac{(1-\lambda)\,\lambda^{t-s}}{1-\lambda^{t+1}}
  \label{eq:const}
\end{equation}
for every $\omega$: the weight of a window falls geometrically with its age.
\end{proposition}
\noindent\emph{Proof.} All windows have the same $\log\omega$, which cancels in the softmax; what remains
is $(t-s)\log\lambda$. The factor $1-\lambda^{t+1}$ only normalises the weights of the windows seen
since the reset, so the state is not pulled towards an empty initial value. With \cref{eq:massseries},
the mixing coefficient after a reset is
\begin{equation}
  \gamma_t=\frac{\lambda\mu_{t-1}}{\lambda\mu_{t-1}+\omega}=\frac{\lambda\,(1-\lambda^{t})}{1-\lambda^{t+1}},
  \label{eq:gconst}
\end{equation}
which rises from $\gamma_0=0$ towards $\lambda$ and, like $\alpha_{t,s}$, does not depend on $\omega$.

This is \Base{} (\cref{sec:memory}), with $\omega=1$ and one learned $\lambda_j$ per part. It is the
simplest way to accumulate a part over time, which is why we use it as the main baseline: \Ours{}
differs from it only through the \emph{variation} of $\omega_t$ and $\lambda_t$ over time (and through
the cap, which a larger evidence level reaches sooner). The comparisons of the two in
\cref{sec:evidence} therefore measure what evidence weighting adds to per-part accumulation: $0.02$\,mm
World MVE on the clean M4Human S3 test set, with an interval that contains zero, $0.46$\,mm MPVE on
mmBody, and a $0.90$\,mm smaller rise in the error of a masked limb in the validation stress
test.

\subsection{Step 7: Effective memory length}
\label{app:memory-length}

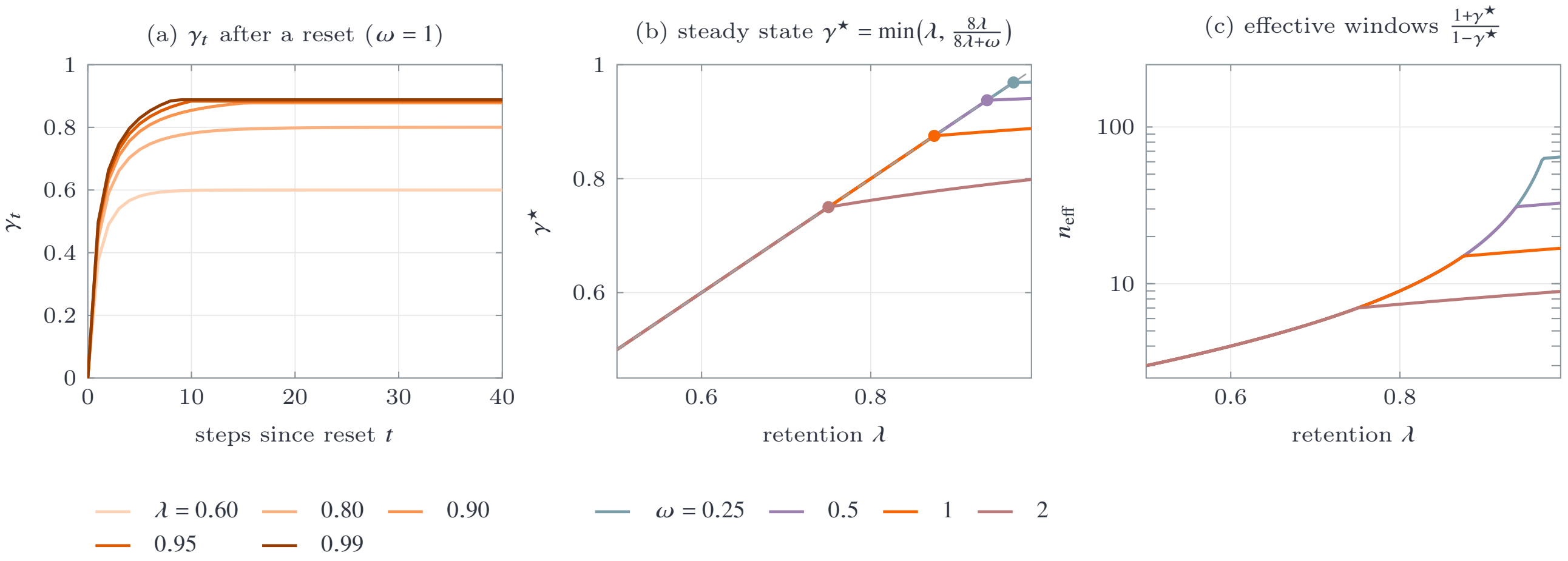
\begin{figure*}[t]
  \centering
  \input{figures/fig_app_length}
  \caption{Retention under constant gains, computed by iterating \cref{eq:gamma,eq:mass} exactly.
  \textbf{(a)}~After a reset, $\gamma_t$ rises from $0$ to its steady state as in \cref{eq:gconst}; for
  $\lambda>7/8$ the cap ($\mumax=8$, $\omega=1$) limits it to $8\lambda/(8\lambda+1)\approx0.88$.
  \textbf{(b)}~Steady state \cref{eq:gstar}: $\gamma^\star=\lambda$ on the dashed diagonal until the cap
  becomes active at $\lambda=1-\omega/8$ (dots). \textbf{(c)}~Effective number of windows (colours as in
  (b)) averaged by the state; larger evidence per window shortens the memory once the cap is active.}
  \label{fig:app-length}
\end{figure*}

Under constant gains the mass approaches $\omega/(1-\lambda)$. If this stays below the cap, the mixing
coefficient settles at $\gamma^\star=\lambda$; otherwise the cap holds the mass at $\mumax$, which
happens exactly when $\lambda>1-\omega/\mumax$:
\begin{equation}
  \gamma^\star=\min\Big(\lambda,\ \frac{\mumax\lambda}{\mumax\lambda+\omega}\Big).
  \label{eq:gstar}
\end{equation}
With geometric weights $\alpha_k=(1-\gamma^\star)(\gamma^\star)^k$ for a window of age $k$, we have
$\sum_k\alpha_k^2=(1-\gamma^\star)^2/(1-(\gamma^\star)^2)=(1-\gamma^\star)/(1+\gamma^\star)$, so the
effective number of windows that the state averages over, and their mean age, are
\begin{equation}
  \begin{aligned}
  N_{\mathrm{eff}}&=\Big({\textstyle\sum_k}\alpha_k^2\Big)^{-1}=\frac{1+\gamma^\star}{1-\gamma^\star},\\
  \bar k&={\textstyle\sum_k}\, k\,\alpha_k=\frac{\gamma^\star}{1-\gamma^\star}.
  \end{aligned}
  \label{eq:neff}
\end{equation}
Two design choices follow from these expressions. With $\omega=1$, the range $\lambda\in(0.5,0.99)$
spans memories from $3$ to about $17$ effective windows: $\lambda=0.5$ gives $\gamma^\star=0.5$ and
$N_{\mathrm{eff}}=3$, while $\lambda=0.99$ is limited by the cap to $\gamma^\star=7.92/8.92\approx0.888$
and $N_{\mathrm{eff}}\approx16.8$, about the length of a $16$-window training clip. And once the cap is
active, more evidence per window shortens the memory, because each new window then displaces a larger
share of a mass that can no longer grow (\cref{fig:app-length}).

\subsection{Step 8: Streaming, resets and padding}
\label{app:streaming}

Because the past enters the update only through the mass, an empty mass works as a reset.

\begin{lemma}[Reset by zero mass]\label{lem:reset}
If $\mu_{s-1}=0$ and $\pi_{s-1}=0$, all outputs from window $s$ on coincide with those of a stream that
is reset immediately before $s$.
\end{lemma}
\noindent\emph{Proof.} A zero mass gives $\gamma_s=0$, so $h_s=q_s$ and $\pi_s=c_s$, and the gate sees
$d_s=\lVert c_s\rVert$, exactly as after a reset.

Three practical facts follow. Padding a short history with empty windows ($r=0$, $c=0$) keeps a reset
state reset and changes no output, which is what lets a fixed batch of $16$ slots evaluate the T16
protocol. The $O(1)$ recursion run from the last reset produces exactly the offline causal computation,
because both evaluate the same recursion on the same inputs in the same order. And T16 differs from the
unbounded stream only after more than $16$ windows without a reset; the windows it discards carry the
total weight $\prod_{u=t-15}^{t}\gamma_u$ in the unbounded stream (\cref{prop:convex}). A deployed
stream therefore keeps only the state left by the previous window, and starting a new track amounts
to setting its mass to zero (\cref{lem:reset}).

\subsection{Metric definitions}
\label{app:metrics}

Let $\hat v,v\in\R^{V\times3}$ be the predicted and ground-truth SMPL-X vertices ($V=10{,}475$),
$\hat\tau,\tau$ the SMPL-X translations, $\hat R_k,R_k\in SO(3)$ the rotations of the $21$ non-root
joints, and $\mathcal R$ the fixed, sex-specific regressor to $22$ joints. For one window,
\begin{align*}
  \text{World MVE} &= \tfrac1V\textstyle\sum_v\lVert\hat v_v-v_v\rVert, \qquad
  \text{TE} = \lVert\hat\tau-\tau\rVert,\\
  \text{World MJE} &= \tfrac1{22}\textstyle\sum_k\lVert(\mathcal R\hat v)_k-(\mathcal Rv)_k\rVert,\\
  \text{Local MVE} &= \tfrac1V\textstyle\sum_v\lVert(\hat v_v-\hat\tau)-(v_v-\tau)\rVert,\\
  \text{MRE} &= \tfrac1{21}\textstyle\sum_{k=1}^{21}\arccos\!\big(\tfrac12(\operatorname{tr}(\hat R_k^\top R_k)-1)\big),\\
  \text{PA-MVE} &= \min_{\sigma>0,\,Q\in SO(3),\,b}\tfrac1V\textstyle\sum_v\lVert\sigma Q\hat v_v+b-v_v\rVert,
\end{align*}
with the alignment computed in closed form~\cite{umeyama1991} (PA-MJE analogously on the regressed
joints), and Distal MVE the Local MVE restricted to the vertices assigned to the left and right ankle,
foot and wrist (SMPL-X parts $7,8,10,11,20,21$). Each metric is averaged over all windows of a split.
The root-orientation error is the geodesic error of the root rotation.

%% file: figures/fig_app_evidence.tex
\includegraphics{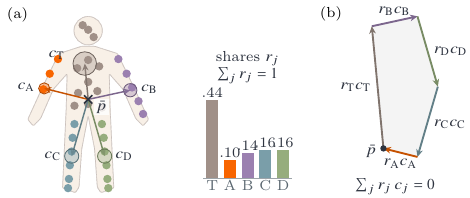}

%% file: figures/fig_app_update.tex
\includegraphics{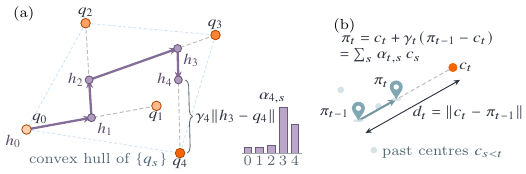}

%% file: figures/fig_app_length.tex
\includegraphics{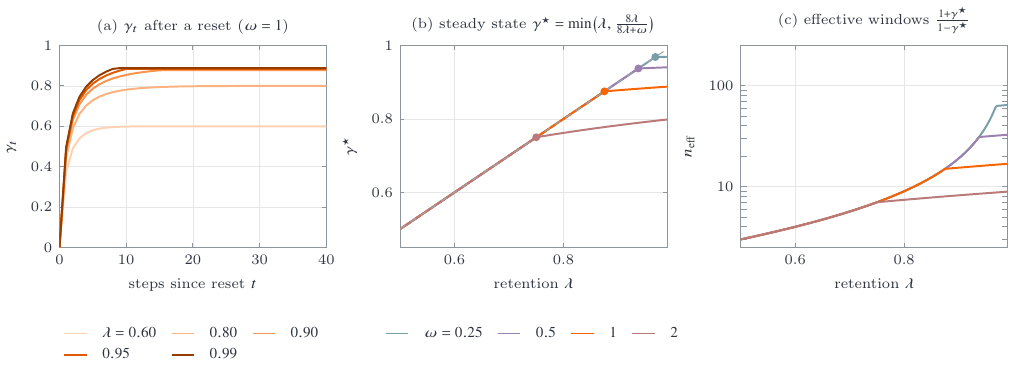}

%% file: sections/B_returns.tex
\section{Radar Returns Near the Joints}
\label{app:returns}

This appendix defines the return counts used in \cref{sec:intro,sec:evidence,sec:discussion}. For every
frame we count the non-zero radar voxels (M4Human) or radar points (mmBody) inside a sphere of radius
$10$\,cm around each ground-truth joint of that frame, at the upper spine, elbows, wrists, knees and
ankles. A joint neighbourhood is \emph{hit} when it contains at least one return. The count measures
where returns occur; it is not a measure of signal strength, of visibility or of model confidence, and
it is computed for analysis only and never enters the model.

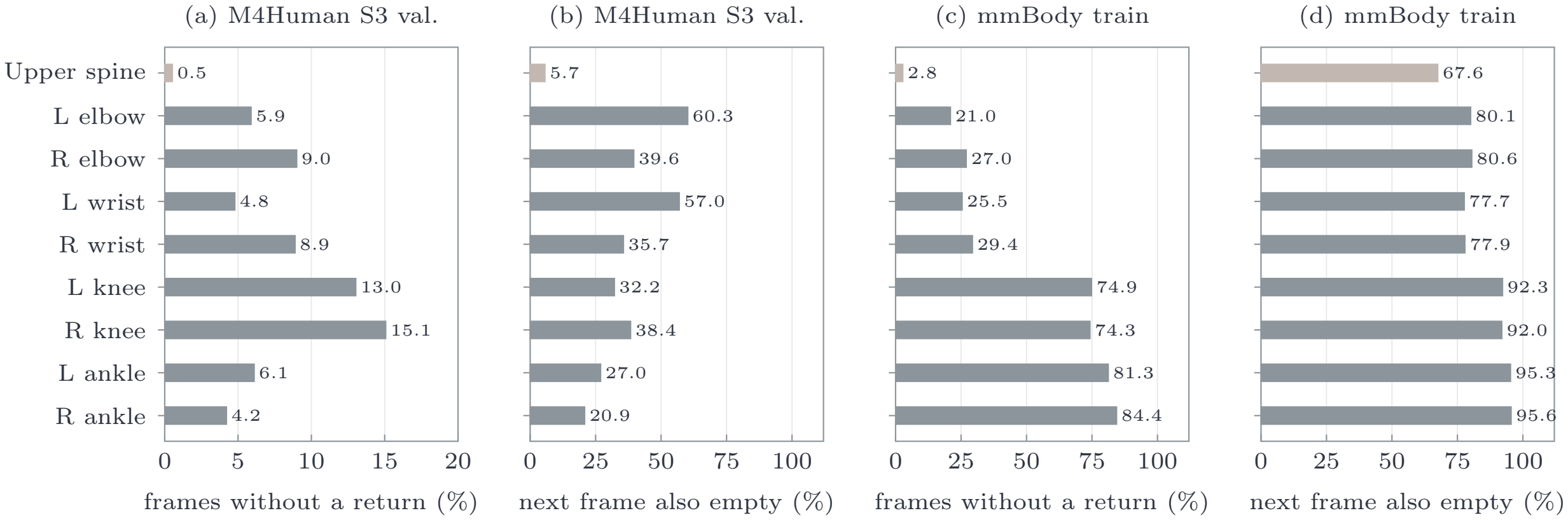
\begin{figure*}[t]
  \centering
  \input{figures/fig_app_returns}
  \caption{Radar returns within $10$\,cm of the ground-truth joints. \textbf{(a,\,c)}~Share of frames in
  which the neighbourhood of the joint holds no return. \textbf{(b,\,d)}~Share of these empty frames whose
  next frame is also empty. (a,\,b): non-zero voxels on the S3 validation set of M4Human; (c,\,d): radar
  points on the training sequences of mmBody. Dark bars: limb joints; light bars: upper spine. Panel (a)
  has its own horizontal scale.}
  \label{fig:app-returns}
\end{figure*}

On M4Human we use the $60$ recordings of the S3 validation set ($39{,}959$ frames), split into continuous
segments at every gap in the frame index. On mmBody we use the $20$ training sequences ($39{,}892$ frames)
for the physical statistics only; no model error is computed there. The two datasets deliver different
representations, so each is compared only across its own body parts. \Cref{fig:app-returns} shows both statistics for every limb joint.

For the error analysis, each wrist and each ankle forms a part window at every time step whose segment
already holds at least $16$ frames. A window is grouped by its \emph{support}, the number of its four
input frames ($t{-}3$ to $t$) in which the joint is hit; windows with one to three hits form the
intermittent group ($24{,}062$ of $155{,}996$ part windows). The local error of a part is the mean
distance over its vertices (wrist, or ankle and foot) after subtracting from each mesh its own SMPL-X
translation. Differences are paired by window and seed, averaged over the three seeds of \cref{tab:s3},
and given $95\%$ intervals from $2{,}000$ bootstrap draws over recordings. With radii of $7.5$ and
$15$\,cm the advantage of \Ours{} over \Base{} in the intermittent group is $0.90$ ($0.44$--$1.38$) and
$1.12$\,mm ($0.12$--$2.14$). The history statistic of \cref{sec:discussion} pools the $1{,}088$ wrist and
ankle windows without any hit in the four input frames and searches lags $4$ to $15$ for a hit, with and
without the requirement that the joint then lay within $10$\,cm of its current position.

%% file: figures/fig_app_returns.tex
\includegraphics{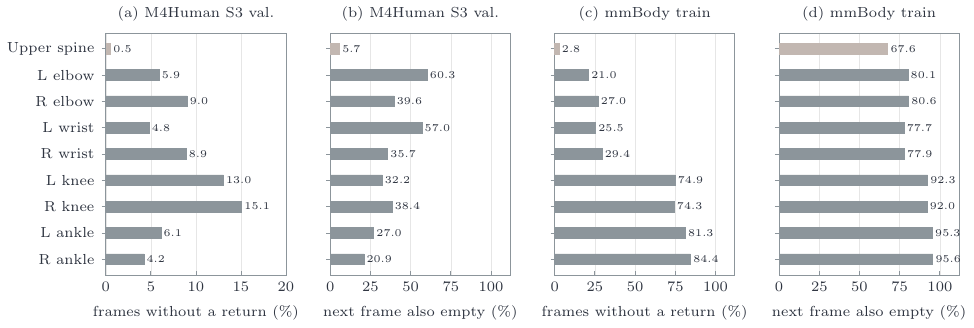}